\documentclass[10pt,twocolumn,letterpaper]{article}
\usepackage{lmodern}
\usepackage[margin=1in,columnsep=20pt,footskip=25pt]{geometry}
\usepackage{iftex}
\usepackage{amsmath,amssymb,bm}
  \usepackage[T1]{fontenc}
  \usepackage[utf8]{inputenc}
  \usepackage[tt=false,type1=true]{libertine}
  \usepackage[varqu]{zi4}
  \usepackage[libertine]{newtxmath}
\ifdefined\symbf\renewcommand{\boldsymbol}[1]{\symbf{#1}}\fi
\usepackage{microtype}
\usepackage{booktabs,tabularx}
\usepackage{algorithm,algpseudocode}
\usepackage{graphicx}
\usepackage{subcaption}
\usepackage{adjustbox}
\usepackage[numbers,sort&compress]{natbib}
\usepackage{xcolor}
\usepackage{tcolorbox}
\definecolor{cameraaccent}{HTML}{5965A8}
\definecolor{cameratint}{HTML}{F7F8FC}
\definecolor{cameraborder}{HTML}{C9CFE4}
\definecolor{cameraink}{HTML}{242B49}
\definecolor{cameramuted}{HTML}{5C6176}
\definecolor{cameralinkpurple}{HTML}{61528D}
\newcommand{\cameraawardurl}{https://weibo.com/2/detail/5370963852005381}
\newcommand{\cameracompetitionurl}{https://fintechathon.g-ican.com/}
\newcommand{\cameraemail}[1]{\href{mailto:#1}{\texttt{#1}}}
\newtcolorbox{cameraabstractbox}{%
  width=\textwidth,
  colback=cameratint,colframe=cameraborder,coltext=black,
  boxrule=0.45pt,arc=1.8mm,outer arc=1.8mm,
  left=12pt,right=12pt,top=10pt,bottom=10pt,
  boxsep=0pt,before skip=0pt,after skip=0pt,
}

\usepackage[hidelinks,breaklinks=true,hyperfootnotes=false]{hyperref}
\hypersetup{
  pdftitle={CAMERA: Coverage-Aware Multimodal Enterprise Risk Assessment},
  pdfauthor={Yuyang Shen; Dingcheng Liu; Peng Wang; Pan Wei; Shan Dai},
  pdfsubject={Preprint}
}

\algrenewcommand\algorithmicindent{1em}
\usepackage{xurl}

\AtBeginDocument{\lefthyphenmin=2\relax\righthyphenmin=3\relax}
\makeatletter
\renewcommand\section{\@startsection{section}{1}{0pt}%
  {-1.5ex plus -.4ex minus -.2ex}{.7ex}{\large\bfseries}}
\renewcommand\subsection{\@startsection{subsection}{2}{0pt}%
  {-1.5ex plus -.3ex minus -.2ex}{.6ex}{\fontsize{10.8}{12.8}\selectfont\bfseries\raggedright}}
\renewcommand\subsubsection{\@startsection{subsubsection}{3}{0pt}%
  {-1ex plus -.2ex minus -.1ex}{.4ex}{\normalsize\bfseries\raggedright}}
\renewcommand\paragraph{\@startsection{paragraph}{4}{0pt}%
  {.7ex}{-.6em}{\normalsize\bfseries}}
\makeatother
\renewenvironment{abstract}{%
  \noindent{\color{cameraaccent}\large\bfseries Abstract}\par
  \vspace{5pt}\noindent\ignorespaces
}{\par\vspace{7pt}}
\newcommand{\G}{\mathcal G}
\newcommand{\V}{\mathcal V}
\newcommand{\E}{\mathcal E}
\newcommand{\N}{\mathcal N}
\newcommand{\D}{\mathcal D}
\newcommand{\M}{\mathcal M}
\newcommand{\R}{\mathbb R}

\newcommand{\bh}{\mathbf h}
\newcommand{\bmess}{\mathbf m}
\newcommand{\bs}{\mathbf s}
\newcommand{\bo}{\mathbf o}

\newcommand{\bg}{\mathbf g}
\newcommand{\bp}{\mathbf p}

\newcommand{\bzero}{\mathbf 0}
\DeclareMathOperator{\softmax}{softmax}

\DeclareMathOperator{\LN}{LN}
\DeclareMathOperator{\simc}{sim}
\newcommand{\concat}{\,\Vert\,}

\title{CAMERA: Coverage-Aware Multimodal\\Enterprise Risk Assessment}
\author{%
  Yuyang Shen\textsuperscript{1,2,*}\quad
  Dingcheng Liu\textsuperscript{1,2,*}\quad
  Peng Wang\textsuperscript{1}\quad
  Pan Wei\textsuperscript{1}\quad
  Shan Dai\textsuperscript{2,1,\textdagger}\\[0.5em]
  {\normalsize\textsuperscript{1}The Chinese University of Hong Kong, Shenzhen, China}\\[0.12em]
  {\normalsize\textsuperscript{2}Shenzhen Research Institute of Big Data, Shenzhen, China}\\[0.4em]
  {\small\cameraemail{yuyangshen@link.cuhk.edu.cn}\quad
    \cameraemail{dingchengliu@link.cuhk.edu.cn}\quad
    \cameraemail{pengwang@link.cuhk.edu.cn}}\\[0.15em]
  {\small\cameraemail{panwei@link.cuhk.edu.cn}\quad
    \cameraemail{daishan@cuhk.edu.cn}}%
}
\date{}
\newcommand{\cameraawardnote}{%
  This revised research manuscript builds on the project awarded
  \href{\cameraawardurl}{First Prize}
  in the Data Analysis Track of the
  \href{\cameracompetitionurl}{2026 Shenzhen International FinTech Competition (FinTechathon)}.%
}
\makeatletter
\def\@maketitle{%
  \newpage\null\vskip -.5em
  \begin{center}
    {\fontsize{19}{22}\selectfont\bfseries\color{cameraink}\@title\par}
    \vskip .85em
    {\fontsize{11.5}{14}\selectfont
      \begin{tabular}[t]{c}\@author\end{tabular}\par}
  \end{center}
  \vskip .6em
  \cameraabstractkeywords
}
\makeatother

\newcommand{\cameraabstractkeywords}{%
\begingroup
\centering
\begin{cameraabstractbox}

\begin{abstract}
Financial statements can lag behind changes in operating conditions, while news coverage may omit details relevant to corporate risk. Publicly available visual evidence, such as photographs of production facilities and warehouses, can expose physical operating conditions omitted from disclosures. Yet its practical use is constrained by two structural bottlenecks: visual coverage is very sparse and uneven across firms, and scarce risk labels preclude training multimodal semantics from scratch. We address both challenges with \textbf{Coverage-Aware Multimodal Enterprise Risk Assessment (CAMERA)}, a framework that embeds a graph-structured low-rank adapter inside a pretrained vision--language model (VLM) to jointly reason over financial records, news, images, and directed corporate relationships. Grounded in an empirical audit of U.S.\ corporate archives, CAMERA introduces three targeted operators in a shared low-dimensional space: (i) \emph{selective cross-modal alignment} aligns and fuses verified text--image pairs while retaining unpaired evidence; (ii) \emph{missingness-aware hierarchical aggregation} pools evidence within and across observed modalities without imputation; and (iii) \emph{coverage-aware directed relation aggregation} decouples neighbor pooling from channel fusion to avoid inherently favoring denser channels. CAMERA writes each updated firm state to a company token and predicts risk from a subsequent decision token. The VLM can then explain a fixed prediction using dated evidence and message-masking results. On U.S.\ FY2025 benchmarks, CAMERA outperforms all baselines on multiple metrics. Ablations highlight the complementary contributions of visual and textual evidence, while message masking and case studies reveal how relational information shapes predictions and supports traceable risk explanations.
\end{abstract}
\small\noindent\textbf{Keywords:} corporate risk prediction, multimodal attributed graphs, vision-language models, low-rank adaptation.\par
\vspace{4pt}
{\color{cameralinkpurple}%
\noindent
\href{https://github.com/yuyangshen-02/camera}{%
\makebox[1.2em][c]{\raisebox{-.15em}{\includegraphics[height=.90em]{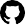}}}%
\hspace{.4em}\nolinkurl{https://github.com/yuyangshen-02/camera}}\par
\noindent
\href{https://huggingface.co/w90q8j/CAMERA-Llama-3.2}{%
\makebox[1.2em][c]{\raisebox{-.23em}{\includegraphics[height=1.06em]{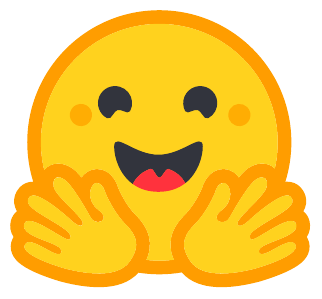}}}%
\hspace{.4em}\nolinkurl{https://huggingface.co/w90q8j/CAMERA-Llama-3.2}}\par
}
\end{cameraabstractbox}\par
\endgroup
\vspace{.8em}
}

\begin{document}\maketitle
\begingroup
  \renewcommand{\thefootnote}{\fnsymbol{footnote}}
  \footnotetext[1]{Contributed equally.}
  \footnotetext[2]{Corresponding author: Shan Dai, \href{mailto:daishan@cuhk.edu.cn}{daishan@cuhk.edu.cn}.}
\endgroup

\section{Introduction}
\label{sec:introduction}

\begin{figure*}[t]
    \centering
    \includegraphics[width=\textwidth]{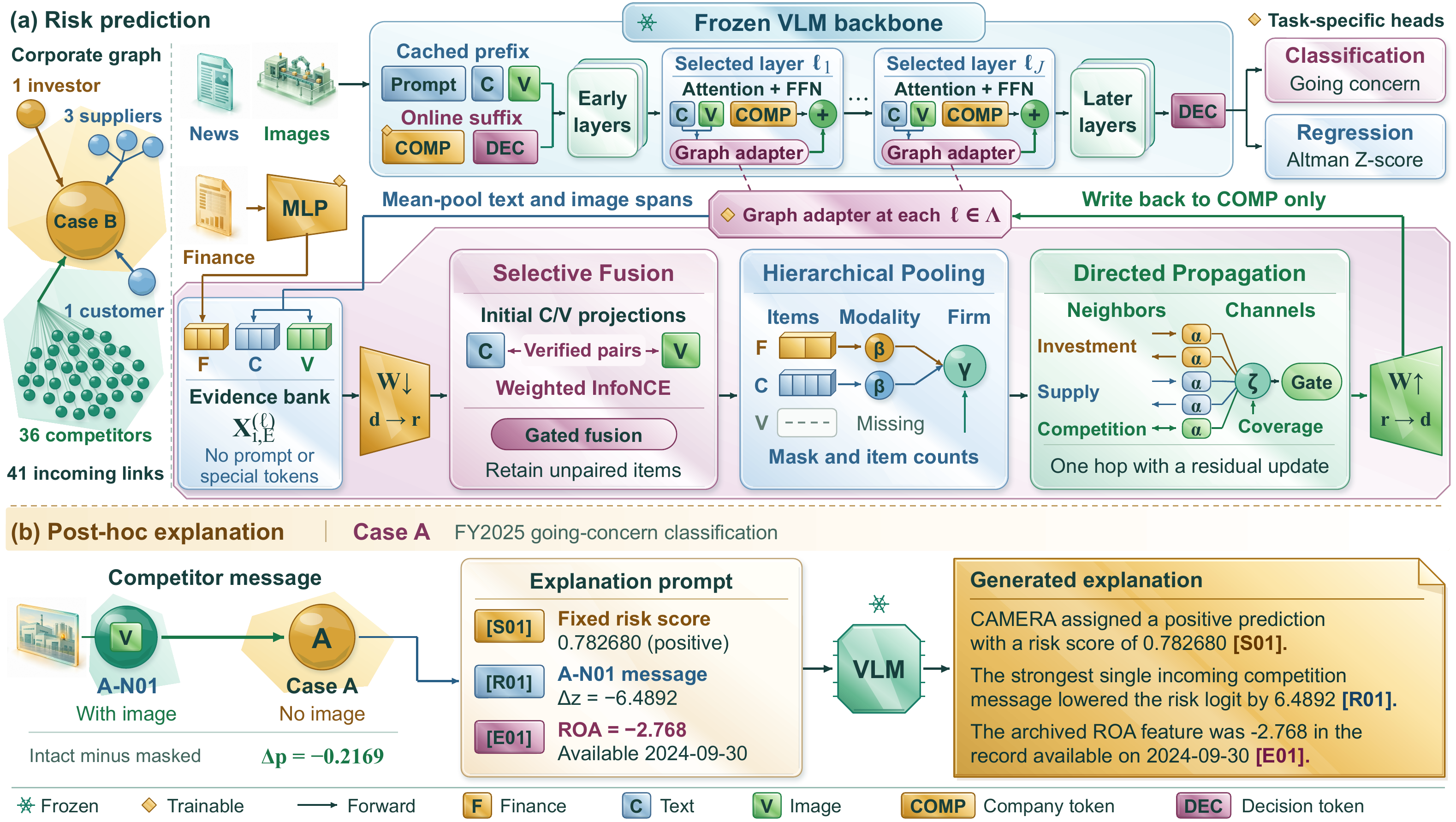}
    \caption{Overview of CAMERA. \textbf{(a)} After each selected VLM layer, the graph adapter fuses multimodal evidence, propagates firm states along directed relations, and updates only \texttt{[COMP]}. Prediction uses the final state of \texttt{[DEC]}. \textbf{(b)} The frozen VLM optionally explains the fixed prediction using dated evidence and message-masking attributions.}
    \label{fig:camera-overview}
\end{figure*}

Timely corporate risk assessment is central to credit allocation, loan monitoring, and counterparty exposure management. While financial statements remain the primary analytical anchor, periodic reporting can lag behind operational deterioration, and selective disclosure or earnings management can obscure underlying distress. Prior work supplements accounting ratios with corporate disclosures and news~\cite{mai2019bankruptcy,che2024multimodal}, showing that negative news language predicts earnings weakness beyond historical financials~\cite{tetlock2008more}. However, news coverage may omit operational details, while ties between firms and media outlets can influence both the selection and tone of reported events~\cite{solomon2012selective,gurun2012hype}, underscoring the need for independent corroborating evidence.

\begin{figure}[t]
    \centering
    \includegraphics[width=\columnwidth]{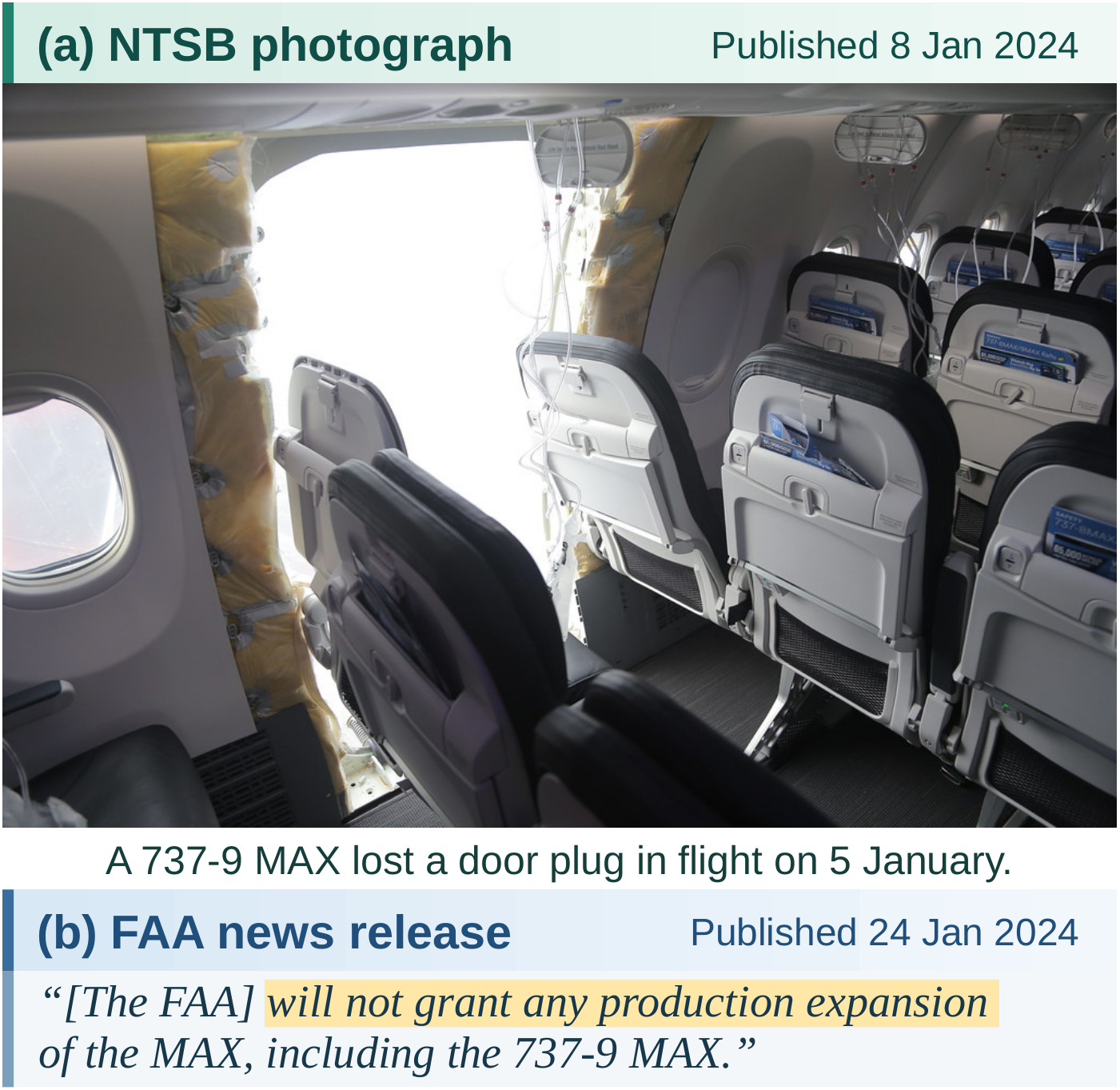}
    \caption{Combining visual evidence of aircraft damage (a) with news of regulatory restrictions on production expansion (b) helps assess the risk of delivery delays and revenue gaps.}
    \label{fig:visual_news}
\end{figure}

Public visual evidence, such as images of production facilities, warehouses, products, and filing attachments, offers a direct window into physical operating conditions that accounting numbers and prose may omit. For example, the NTSB published a photograph showing the opening left by a missing door plug on a Boeing 737-9 MAX~\cite{ntsb2024flight1282}. Sixteen days later, the FAA announced restrictions on 737 MAX production expansion~\cite{faa2024max}. As Figure~\ref{fig:visual_news} illustrates, combining visual evidence of physical damage with regulatory news can help identify risks to future deliveries and revenues. At the same time, pretrained vision--language models (VLMs) make it feasible to interpret such imagery jointly with business text~\cite{yan2025magb,sun2026mario,yang2026omgvlm}.

Deploying visual evidence for enterprise risk assessment, however, confronts two obstacles. First, \textbf{visual coverage is sparse and highly skewed}: due to uneven disclosure practices and collection constraints, most firms in our archive lack usable imagery, limiting models that evaluate firms in isolation. Second, \textbf{risk labels are scarce}: positive distress events are too infrequent to support learning rich visual--textual semantics from scratch. Together, these challenges motivate propagating visual and operational signals across connected firms via a directed corporate graph encompassing investment, supply-chain, and competition links~\cite{bi2022company,zhang2024hetcan}. They also motivate parameter-efficient adaptation of a pretrained VLM backbone to leverage the joint semantic representations of text and images learned during pretraining.

To address these challenges, we propose \textbf{Coverage-Aware Multimodal Enterprise Risk Assessment (CAMERA)}, which integrates financial records, news, images, and directed corporate relations through a graph-structured low-rank adapter within a pretrained VLM. Our empirical analysis of U.S.\ corporate archives (Section~\ref{sec:preliminary}) motivates three components. First, \emph{selective cross-modal alignment} weights contrastive learning and fusion by verified correspondence cues while retaining unpaired evidence. Second, \emph{missingness-aware hierarchical aggregation} pools observations within each modality before combining available modalities with explicit missingness indicators, avoiding count dominance and imputation. Third, \emph{coverage-aware directed relation aggregation} addresses relational imbalance by separating within-channel attention from cross-channel fusion, with shared weights and low-rank channel residuals. Updated firm states are written back to the VLM's company token, enabling prediction from the subsequent decision token and optional evidence-grounded explanations (Figure~\ref{fig:camera-overview}). Our contributions are threefold:
\begin{itemize}
    \item \textbf{Problem formulation and empirical diagnosis.} We formulate corporate risk assessment as incomplete multimodal attributed graph learning with visual Web evidence, and empirically characterize correspondence sparsity, modality missingness, and relation imbalance in U.S.\ corporate archives.
    \item \textbf{Coverage-aware VLM graph adaptation.} We introduce CAMERA, embedding selective alignment, missingness-aware hierarchical pooling, and coverage-aware directed propagation into a low-rank VLM adapter that supports caching of frozen prefixes and attribution by message masking.
    \item \textbf{Benchmark validation and mechanism analysis.} On fixed U.S.\ FY2025 splits, CAMERA achieves the highest P@60\%R and ROC--AUC for going-concern classification and the lowest MAE and MedAE for Altman Z-score regression. Ablations reveal that removing images and text yields the largest declines in precision and ROC--AUC, respectively, while message masking quantifies prediction sensitivity to individual links and relation channels.
\end{itemize}

\section{Related Work}
\label{sec:related}

\paragraph{Corporate risk prediction.}
Classical distress models rely on accounting ratios via discriminant analysis~\cite{altman1968financial} and logistic regression~\cite{ohlson1980financial}, later augmented with textual disclosures and news~\cite{mai2019bankruptcy,che2024multimodal,xiong2026bankruptcy}. Graph-based risk models capture inter-firm spillovers through supply chains~\cite{yang2020sme} and heterogeneous metapaths~\cite{zhang2024hetcan}. Company-as-Tribe~\cite{bi2022company} combines investment tribes with a news-derived company graph, and KT-GNN~\cite{bi2023silent} transfers knowledge from attribute-rich (\textit{vocal}) to attribute-sparse (\textit{silent}) nodes. We extend this literature to incorporate sparse visual evidence alongside incomplete multimodal firm attributes.

\paragraph{Multimodal attributed graph learning.}
Recent benchmarks and architectures unify relational structure with text and image attributes. MAGB~\cite{yan2025magb} compares GNN-as-Predictor and VLM-as-Predictor paradigms; Graph4MM~\cite{ning2025graph4mm} weaves multi-hop structure into cross-modal attention; MARIO~\cite{sun2026mario} and OMG-VLM~\cite{yang2026omgvlm} leverage instruction-tuned VLMs over multimodal graphs. Unlike standard settings with one-to-one text--image node attributes, enterprise risk involves variable-sized evidence sets per firm with largely unverified cross-modal pairing and severe modality missingness.

\paragraph{Structure-aware low-rank adaptation.}
Building on LoRA~\cite{hu2022lora} and nonlinear low-dimensional adapters~\cite{liu2023loda}, GraphAdapter~\cite{huang2024graphadapter}, G-Adapter~\cite{gui2024gadapter}, and GraphLoRA~\cite{mu2026graphlora} inject graph convolutions into pretrained language or graph Transformers. CAMERA extends this read--transform--write paradigm to multimodal VLMs, aggregating current layer text/image states with numerical financials through a missingness- and coverage-aware company hierarchy before writing back to a dedicated company token.

\paragraph{Modality missingness, alignment, and relational imbalance.}
For incomplete modalities, GRE-MC~\cite{li2026gremc} reconstructs missing features via subgraph retrieval, whereas CAMERA avoids imputation by hierarchically pooling observed evidence with explicit availability encodings. For cross-modal alignment, CLIP~\cite{radford2021clip} and MISA~\cite{hazarika2020misa} motivate our selective alignment of verified pairs while retaining modality-specific signals. HAN~\cite{wang2019han} and R-GCN~\cite{schlichtkrull2018rgcn} inform our decoupled node or channel attention and relational transformations.

\section{Preliminary Analysis}
\label{sec:preliminary}

To ground our architecture in real-world data characteristics, we audit archived news, images, and corporate relations for 3{,}851 U.S.-listed firms (2023--2024). RavenPack~\cite{ravenpack} provides company--story records, Wikimedia Commons~\cite{wikimedia_commons} and Openverse~\cite{openverse} provide independently collected images, and a separate relation archive supplies corporate links (financial statements are excluded from these descriptive counts). Table~\ref{tab:prelim_totals} summarizes the evidence archive.

\begin{table}[t]
\centering
\caption{Archived news and visual evidence for 3{,}851 U.S.-listed companies.}
\label{tab:prelim_totals}
\footnotesize
\setlength{\tabcolsep}{4pt}
\renewcommand{\arraystretch}{1.06}
\begin{tabular}{@{}lr@{}}
\toprule
Statistic & Count \\
\midrule
Companies with usable news & 3{,}593 \\
Distinct company--story links & 430{,}801 \\
Kept image assets & 6{,}881 \\
Companies with a kept image & 880 \\
Assets with a recovered usable description & 766 \\
Verified article--image pairs & 51 \\
\bottomrule
\end{tabular}
\end{table}

\begin{figure*}[t]
    \centering
    \begin{subfigure}[t]{0.24\textwidth}
        \centering
        \includegraphics[width=\linewidth,keepaspectratio]{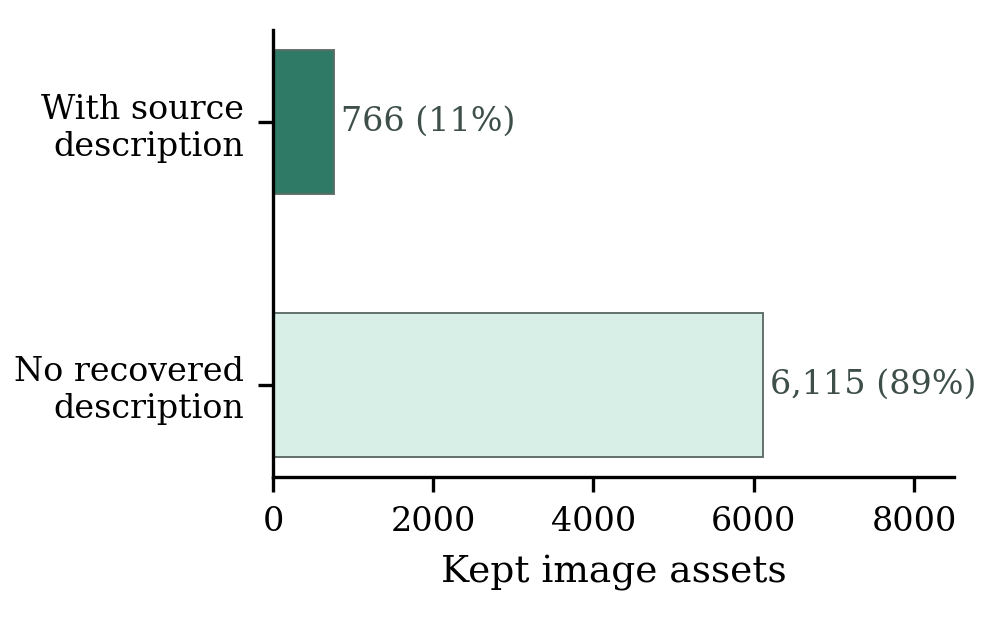}
        \caption{}\label{fig:pair_composition}
    \end{subfigure}\hfill
    \begin{subfigure}[t]{0.24\textwidth}
        \centering
        \includegraphics[width=\linewidth,keepaspectratio]{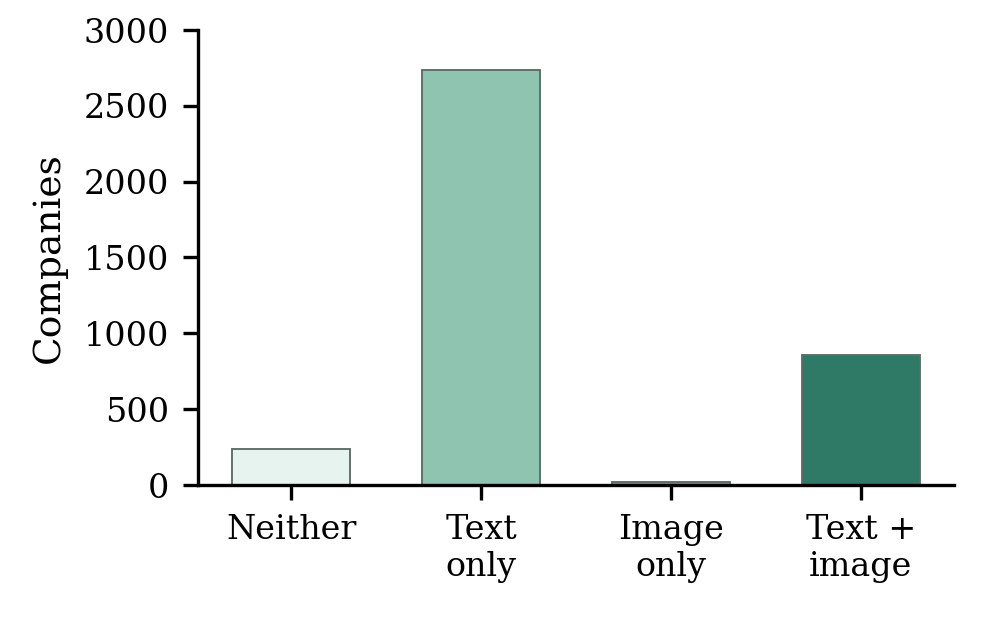}
        \caption{}\label{fig:modality_coverage}
    \end{subfigure}\hfill
    \begin{subfigure}[t]{0.24\textwidth}
        \centering
        \includegraphics[width=\linewidth,keepaspectratio]{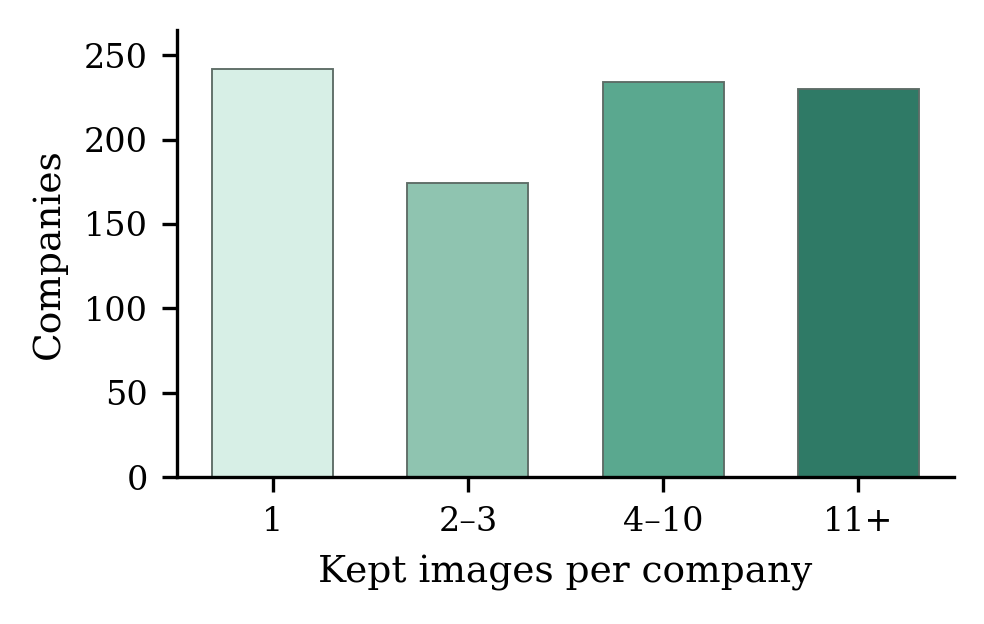}
        \caption{}\label{fig:image_count}
    \end{subfigure}\hfill
    \begin{subfigure}[t]{0.24\textwidth}
        \centering
        \includegraphics[width=\linewidth,keepaspectratio]{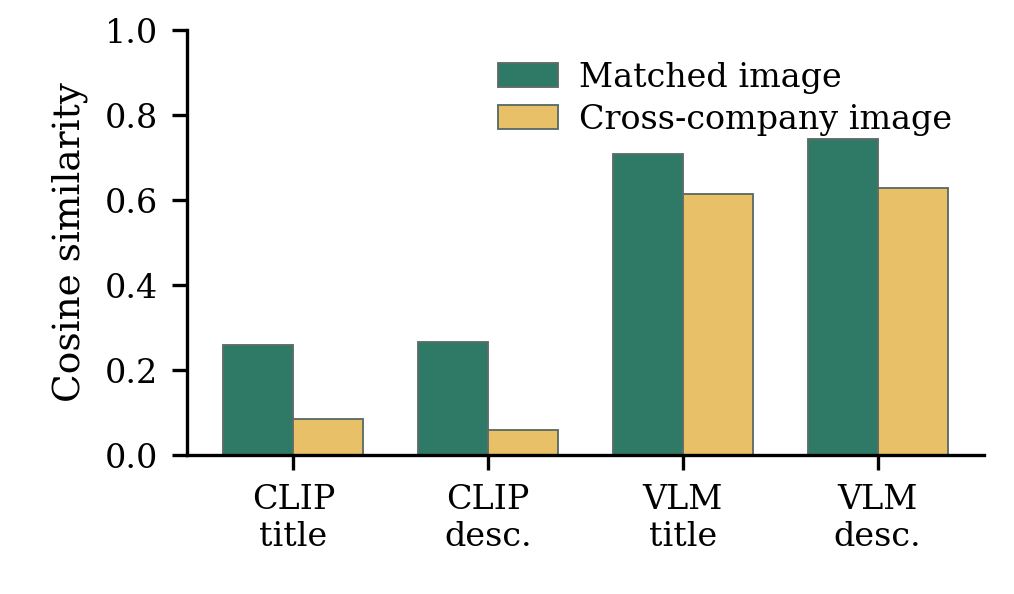}
        \caption{}\label{fig:cosine_similarity}
    \end{subfigure}
    \caption{Preliminary analysis of archived evidence for 3{,}851 U.S.-listed companies. (a) Retained image assets with and without a usable recovered source description. (b) Company-level availability of news and images, including 22 firms with images only. (c) Kept-image counts among firms with visual evidence. (d) Mean cosine similarity of matched and cross-company pairs for frozen CLIP and Qwen2.5-VL (VLM), using archive titles or source descriptions (desc.).}
    \label{fig:preliminary_panels}
\end{figure*}

\subsection{Imperfect Cross-Modal Correspondence}
\label{sec:prelim_correspondence}
The 6{,}881 distinct image assets yield 6{,}885 company--image links. Although 97.9\% of these links (6{,}743) involve firms with news, only 11.1\% of the assets (766) have a usable description beyond the filename (Figure~\ref{fig:preliminary_panels}a), and only 51 verified article--image pairs exist across 50 firms in the going-concern archive. Treating all same-company text and images as positive pairs would inject severe alignment noise. We therefore align and fuse only verified pairs while preserving unpaired observations (Section~\ref{sec:alignment}).

\subsection{Modality Sparsity and Volume Skew}
\label{sec:prelim_sparsity}
We also measure how evenly text and visual evidence are distributed across firms and within firms. Coverage is sharply asymmetric (Figure~\ref{fig:preliminary_panels}b): 71.0\% of firms (2{,}735) have news only, 22.3\% (858) have both news and images, 0.6\% (22) have images only, and 6.1\% (236) have neither. Across the 3{,}593 firms with news, the archive contains 430{,}801 company--story links (about 120 per firm), whereas only 880 firms (22.9\%) have any retained image (median 4, mean 7.8; Figure~\ref{fig:preliminary_panels}c). With flat averaging, each modality's contribution scales with its item count. Imputing visual features would require estimates for over 77\% of firms. We therefore adopt \emph{missingness-aware hierarchical aggregation}, normalizing within each modality before fusing only observed modalities with explicit availability indicators (Section~\ref{sec:missing}).

\subsection{Sparse and Uneven Relation Coverage}
\label{sec:prelim_relations}
Further, we analyze the density and degree distribution of investment, supply-chain, and competition links (merging opposite directions for descriptive counts). The U.S.\ graph is sparse overall (27{,}995 distinct pairs, 0.378\% density; Table~\ref{tab:prelim_relations}), yet highly uneven across channels: competition reaches the most firms (71.7\%), whereas supply has the most pairs (12{,}218). Among firms with at least one link of the respective type, the median degree is 5 for both competition and supply but only 1 for investment. Moreover, 48.7\% of firms have all three relation types, 5.8\% have competition only, and 13.7\% are isolated; only 18 company pairs share all three relation types. At a given firm, pooling all neighbors together can favor the most numerous relation by count alone. Isolated firms must rely on their own evidence. This motivates \emph{coverage-aware directed relation aggregation}: decoupling within-channel pooling from cross-channel fusion, sharing base parameters with low-rank channel residuals, and preserving own-company states via gated residuals (Section~\ref{sec:graph_structure}).

\begin{table}[t]
\centering
\caption{U.S.\ core relation statistics (3{,}851 firms; 0.378\% pair density). Median degree is computed over firms with at least one link in that channel.}
\label{tab:prelim_relations}
\footnotesize
\setlength{\tabcolsep}{3.5pt}
\renewcommand{\arraystretch}{1.06}
\begin{tabular}{@{}lrrr@{}}
\toprule
Relation & Distinct pairs & Companies & Median neighbors \\
\midrule
Competition & 10{,}189 & 2{,}761 & 5 \\
Supply & 12{,}218 & 2{,}552 & 5 \\
Investment & 6{,}582 & 2{,}652 & 1 \\
\midrule
Competition only & -- & 225 (5.8\%) & -- \\
All three types & -- & 1{,}874 (48.7\%) & -- \\
No relations & -- & 528 (13.7\%) & -- \\
\bottomrule
\end{tabular}
\end{table}

\subsection{Pretrained Visual--Textual Grounding}
\label{sec:prelim_vlm}
We compare matched and cross-company image--text pairs using frozen CLIP ViT-L/14~\cite{radford2021clip} and Qwen2.5-VL-Instruct~\cite{bai2025qwen}. Table~\ref{tab:prelim_sim} and Figure~\ref{fig:preliminary_panels}d report title similarities for 1{,}308 randomly sampled images and description similarities for the 143 with usable descriptions. Both encoders assign higher mean similarity to matched pairs. When both text types are evaluated on the same 143 images, the matched-minus-shuffled gap increases from 0.167 to 0.208 for CLIP and from 0.082 to 0.115 for Qwen2.5-VL when descriptions replace titles. This diagnostic measures semantic correspondence; the prediction experiments use a different backbone (Appendix~\ref{app:baseline_hyperparameters}).

\begin{table}[t]
\centering
\caption{Matched vs.\ cross-company cosine similarity on sampled U.S.\ image assets.}
\label{tab:prelim_sim}
\footnotesize
\setlength{\tabcolsep}{4pt}
\renewcommand{\arraystretch}{1.06}
\begin{tabular}{@{}llrrr@{}}
\toprule
Encoder & Text & $n$ & Matched & Shuffled \\
\midrule
CLIP & title & 1{,}308 & 0.259 & 0.086 \\
CLIP & description & 143 & 0.265 & 0.058 \\
Qwen2.5-VL & title & 1{,}308 & 0.708 & 0.614 \\
Qwen2.5-VL & description & 143 & 0.743 & 0.628 \\
\bottomrule
\end{tabular}
\end{table}

\section{Methodology}
\label{sec:methodology}

\textbf{CAMERA} integrates financial records, text, images, and directed corporate relations through a low-rank graph adapter embedded inside a pretrained VLM (Figure~\ref{fig:camera-overview}).

\subsection{Multimodal Evidence Encoding and Adapter Interface}
\label{sec:encoding}
\label{sec:adapter}
\label{sec:interface}

For an annual snapshot, each company $i\in\{1,\ldots,N\}$ (out of $N$ firms) holds evidence sets $\D_i^{(m)}$ across modalities $m\in\M=\{F,C,V\}$ (finance, text, vision), with item counts $n_{i,m}=|\D_i^{(m)}|$, count vector $\mathbf n_i=[n_{i,F},n_{i,C},n_{i,V}]\in\mathbb{Z}_{\ge 0}^{1\times 3}$, and total items $n_i=\sum_{m\in\M}n_{i,m}$. Let $d$ denote the VLM hidden width, $r\ll d$ the graph bottleneck width, and $L_{\mathrm{tot}}$ the number of VLM layers. Throughout, superscript $(\ell)$ indexes VLM layer $\ell\in\{1,\ldots,L_{\mathrm{tot}}\}$ ($0$ denotes input embeddings), while $(\ell,-)$ and $(\ell,+)$ denote states before and after adapter write-back at layer $\ell$.

\paragraph{Financial and native VLM encoding.}
For $p$ accounting indicators, let $\mathbf X_{i,F}\in\R^{n_{i,F}\times p}$ contain the raw financial records and let $\mathbf Q_{i,F}\in\{0,1\}^{n_{i,F}\times p}$ mark observed entries. We standardize observed values using training statistics and fill missing entries with zero to obtain $\overline{\mathbf X}_{i,F}$. A trainable MLP $E_F:\R^{2p}\to\R^d$ takes each standardized row concatenated with its binary mask:
\begin{equation}
    \mathbf X_{i,F}^{(0)}
    =E_F\!\left(\overline{\mathbf X}_{i,F}\concat\mathbf Q_{i,F}\right)
    \in\R^{n_{i,F}\times d}.
    \label{eq:financial}
\end{equation}
Financial vectors bypass the VLM and are reused at every depth, i.e., $\mathbf X_{i,F}^{(\ell)}=\mathbf X_{i,F}^{(0)}$. The task prompt, text and images form a fixed evidence prefix. A learnable company token \texttt{[COMP]} and a decision token \texttt{[DEC]} form the causal suffix:
\begin{equation}
\begin{aligned}
 \mathbf P_i^{\mathrm{in}}&=\operatorname{Pack}\bigl(\mathbf X_{i,\mathrm{prompt}},
 E_C(\mathbf X_{i,C}), E_V(\mathbf X_{i,V})\bigr),\\
 \mathbf X_{i,\mathrm{seq}}^{(0,+)}
 &=\operatorname{Pack}\bigl(\mathbf P_i^{\mathrm{in}},\texttt{[COMP]},\texttt{[DEC]}\bigr).
\end{aligned}
 \label{eq:input_sequence}
\end{equation}
Here $E_C$ and $E_V$ denote the frozen text and vision encoders. The notation groups all inputs logically: when the backbone uses cross-attention, image spans refer to projected visual memory rather than decoder positions. We write the layer output before graph adaptation as $\mathbf X_{i,\mathrm{seq}}^{(\ell,-)}=\operatorname{VLM}_{\ell}(\mathbf X_{i,\mathrm{seq}}^{(\ell-1,+)})$, including the corresponding visual memory in this notation. For each text or image item $a$, we average the states in its span $\mathcal I_{ia}^{(m)}$:
\begin{equation}
 \begin{aligned}
 \mathbf X_{i,m}^{(\ell)}[a,:]
 &=\operatorname{Mean}\!\left(\mathbf X_{i,\mathrm{seq}}^{(\ell,-)}[\mathcal I_{ia}^{(m)},:]\right)\\
 &\in\R^{1\times d},\qquad m\in\{C,V\},
 \end{aligned}
 \label{eq:modality_readout}
\end{equation}
forming $\mathbf X_{i,m}^{(\ell)}\in\R^{n_{i,m}\times d}$, with $\mathbf X_{i,m}^{(0)}$ computed analogously from native embeddings. Vertically stacking $\mathbf X_{i,F}^{(\ell)}, \mathbf X_{i,C}^{(\ell)}, \mathbf X_{i,V}^{(\ell)}$ yields the evidence bank $\mathbf X_{i,E}^{(\ell)}\in\R^{n_i\times d}$ (excluding prompt and special tokens).

\paragraph{Read--aggregate--write graph adapter.}
At selected depths $\Lambda\subseteq\{1,\ldots,L_{\mathrm{tot}}-1\}$, the adapter down-projects evidence into the shared graph space via a trainable matrix $\mathbf W_{\downarrow}^{(\ell)}\in\R^{d\times r}$:
\begin{equation}
 \mathbf Z_i^{(\ell)} = \mathbf X_{i,E}^{(\ell)} \mathbf W_{\downarrow}^{(\ell)} \in\R^{n_i\times r}.
 \label{eq:context_projection}
\end{equation}
Three data-pattern-aware operators (Section~\ref{sec:data_components}) then fuse items using initial aligned projections $\mathbf S_i\in\R^{n_i\times r}$, pool across observed modalities conditioned on availability vector $\bo_i\in\{0,1\}^{1\times 3}$ and item counts $\mathbf n_i$, and propagate firm states over $K$ graph layers ($k\in\{0,\ldots,K\}$):
\begin{equation}
\begin{aligned}
 \widetilde{\mathbf Z}_i^{(\ell)} &= \operatorname{Fuse}\bigl(\mathbf Z_i^{(\ell)},\mathbf S_i\bigr)\in\R^{n_i\times r},\\
 \bh_i^{(\ell,0)} &= \operatorname{Pool}\bigl(\widetilde{\mathbf Z}_i^{(\ell)};\bo_i,\mathbf n_i\bigr)\in\R^{1\times r},\\
 \mathbf H^{(\ell,K)} &= \operatorname{Propagate}\bigl(\mathbf H^{(\ell,0)},\G\bigr)\in\R^{|\mathcal U|\times r},
\end{aligned}
\label{eq:adapter_core}
\end{equation}
where $\mathbf H^{(\ell,k)}\in\R^{|\mathcal U|\times r}$ stacks company states $\bh_i^{(\ell,k)}\in\R^{1\times r}$ across the batch and its incoming $K$-hop neighborhood $\mathcal U$ over graph $\G$. For each target firm, the updated company state is up-projected via zero-initialized $\mathbf W_{\uparrow}^{(\ell)}\in\R^{r\times d}$ and added exclusively to the \texttt{[COMP]} token state $\mathbf X_{i,\mathrm{comp}}^{(\ell,-)}\in\R^{1\times d}$:
\begin{equation}
 \mathbf X_{i,\mathrm{comp}}^{(\ell,+)}
 =\mathbf X_{i,\mathrm{comp}}^{(\ell,-)}
   +\bh_i^{(\ell,K)}\mathbf{W}_{\uparrow}^{(\ell)}\in\R^{1\times d}.
 \label{eq:readback}
\end{equation}
The adapter leaves all other positions unchanged. At depths outside $\Lambda$ the entire layer output passes through unchanged. Causal attention lets \texttt{[DEC]} read the updated \texttt{[COMP]} in subsequent layers without changing the preceding evidence states (Section~\ref{sec:implementation}).

\subsection{Data-Pattern-Aware Operators}
\label{sec:data_components}

We suppress the VLM depth $\ell$ below while keeping graph layer $k$ explicit. The three operators and early projections are shared across adapter depths.

\subsubsection{Selective Cross-Modal Alignment and Fusion (\texorpdfstring{\(\operatorname{Fuse}\)}{Fuse})}
\label{sec:alignment}

To align verified text--image correspondences without corrupting unpaired items, we project initial embeddings into a shared space $\mathbf S_i^{(m)}=\mathbf X_{i,m}^{(0)}\mathbf P_m\in\R^{n_{i,m}\times r}$ via trainable $\mathbf P_m\in\R^{d\times r}$ for $m\in\{C,V\}$ (setting $\mathbf S_i^{(F)}=\mathbf 0\in\R^{n_{i,F}\times r}$) and vertically stack them into $\mathbf S_i\in\R^{n_i\times r}$. Let $\mathcal P$ contain the verified text--image pairs in the batch subgraph with positive confidence $\omega_{ab}\in(0,1]$, based on captions, source links, or event matches. For $\mathcal P\ne\emptyset$, the weighted bidirectional InfoNCE loss is
\begin{equation}
 \ell_{\mathrm{con}}(a,b)
 =-\log\frac{\exp(\xi_{ab})}
 {\exp(\xi_{ab})+\sum_{c\in\mathcal Q^-_{a\to b}}\exp(\xi_{ac})},
 \label{eq:pair_loss}
\end{equation}
\begin{equation}
 \mathcal L_{\mathrm{align}}
 =\frac{\sum_{(a,b)\in\mathcal P}\omega_{ab}
       [\ell_{\mathrm{con}}(a,b)+\ell_{\mathrm{con}}(b,a)]}
       {2\sum_{(a,b)\in\mathcal P}\omega_{ab}}\in\R,
 \label{eq:alignment_loss}
\end{equation}
where $\xi_{ab}=\simc(\bs_a,\bs_b)/\tau$ is temperature-scaled cosine similarity ($\tau>0$) between projected item rows $\bs_a,\bs_b\in\R^{1\times r}$, and negatives $\mathcal Q^-_{a\to b}$ are drawn from the same modality as $b$, excluding known matches and same-event duplicates. With one target firm per batch ($B=1$), eligible negatives come from the target firm and its one-hop incoming neighbors. If $\mathcal P=\emptyset$, we set $\mathcal L_{\mathrm{align}}=0$ and retain all unpaired evidence.

For each item $a$ (shorthand for item $a$ of modality $m$ in company $i$) with same-company counterparts $\mathcal P(a)$ from these positive-weight pairs, we compute the confidence-weighted counterpart summary $\mathbf c_a\in\R^{1\times r}$ and peak confidence $\kappa_a\in[0,1]$:
\begin{equation}
 \begin{aligned}
 \mathbf c_a&=\frac{\sum_{b\in\mathcal P(a)}\omega_{ab}\bs_b}
                    {\sum_{b\in\mathcal P(a)}\omega_{ab}}\in\R^{1\times r},
 \\
 \kappa_a&=\max_{b\in\mathcal P(a)}\omega_{ab}\in[0,1],
 \end{aligned}
 \label{eq:counterpart_pool}
\end{equation}
both set to zero for unpaired items, including all financial records. Letting $\mathbf z_a=\mathbf z_{ia}^{(m)}\in\R^{1\times r}$ and $\bs_a=\bs_{ia}^{(m)}\in\R^{1\times r}$ denote the corresponding rows of $\mathbf Z_i^{(\ell)}$ and $\mathbf S_i$, item features are updated via a fusion gate $\mathbf g_a^{\mathrm{fuse}}\in(0,1)^{1\times r}$ and a trainable recency encoding $\phi_m:\R\to\R^{1\times r}$ of normalized item age $\delta_{ia}^{(m)}\in[0,1]$:
\begin{align}
 \mathbf g_a^{\mathrm{fuse}}
 &=\sigma\!\left([\mathbf z_a\concat\bs_a\concat\mathbf c_a
           \concat\kappa_a]\mathbf W_f+\mathbf b_f\right)\in(0,1)^{1\times r},
 \label{eq:fusion_gate}\\
 \widetilde{\mathbf z}_{ia}^{(m)}
 &=\LN\!\Bigl(\mathbf z_{ia}^{(m)}+\bs_{ia}^{(m)} \notag\\
 &\quad{}+\kappa_a\mathbf g_a^{\mathrm{fuse}}\odot\mathbf c_a
       +\phi_m(\delta_{ia}^{(m)})\Bigr)\in\R^{1\times r},
 \label{eq:evidence_state}
\end{align}
where $\sigma(\cdot)$ is element-wise sigmoid, $\mathbf W_f\in\R^{(3r+1)\times r}$ and $\mathbf b_f\in\R^{1\times r}$ are trainable parameters, $\odot$ is element-wise multiplication, and $\LN(\cdot)$ is Layer Normalization. Stacking $\widetilde{\mathbf z}_{ia}^{(m)}$ across all $n_i$ items forms $\widetilde{\mathbf Z}_i^{(\ell)}\in\R^{n_i\times r}$. Unmatched items ($\kappa_a=0$) naturally retain their own modality features without noisy cross-modal mixing.

\subsubsection{Missingness-Aware Hierarchical Aggregation (\texorpdfstring{\(\operatorname{Pool}\)}{Pool})}
\label{sec:missing}

To prevent high-volume news from overwhelming scarce images or financials, $\operatorname{Pool}$ aggregates in two stages. First, within each observed modality $m$, intra-modality attention weights $\beta_{ia}^{(m)}\in(0,1]$ incorporate item metadata $\boldsymbol{\eta}_{ia}\in\R^{1\times 2}$ (normalized age $\delta_{ia}^{(m)}$ and $\log(1+\text{duplicate count})$) via a modality-specific scoring MLP $f_{\mathrm{ev}}^{(m)}:\R^{r+2}\to\R$:
\begin{equation}
\begin{aligned}
 \beta_{ia}^{(m)}
 &=\softmax_{a\in\D_i^{(m)}}
       f_{\mathrm{ev}}^{(m)}(\widetilde{\mathbf z}_{ia}^{(m)}\concat\boldsymbol{\eta}_{ia})\in(0,1],\\
 \bh_i^{(m)}
 &=\sum_{a\in\D_i^{(m)}}\beta_{ia}^{(m)}\widetilde{\mathbf z}_{ia}^{(m)}\in\R^{1\times r}.
\end{aligned}
\label{eq:evidence_pool}
\end{equation}
Second, let $o_i^{(m)}=\mathbf{1}[n_{i,m}>0]\in\{0,1\}$ indicate whether modality $m$ is present, forming availability vector $\bo_i=[o_i^{(F)},o_i^{(C)},o_i^{(V)}]\in\{0,1\}^{1\times 3}$, and let $\M_i=\{m\in\M:o_i^{(m)}=1\}$ be the observed modality set. Using a one-hot modality indicator $\mathbf e_m\in\{0,1\}^{1\times 3}$ and cross-modality scoring MLP $f_{\mathrm{mod}}:\R^{r+7}\to\R$, we fuse only observed modalities with attention weights $\gamma_i^{(m)}\in(0,1]$ and add a learned availability bias via $\mathbf W_o\in\R^{3\times r}$:
\begin{equation}
\begin{aligned}
 \gamma_i^{(m)}
 &=\softmax_{m\in\M_i}
   f_{\mathrm{mod}}\!\Bigl(\bh_i^{(m)}\concat\bo_i\\
 &\qquad{}\concat\log(1+n_{i,m})\concat\mathbf e_m\Bigr)\in(0,1],\\
 \bh_i^{(0)}
 &=\sum_{m\in\M_i}\gamma_i^{(m)}\bh_i^{(m)}+\bo_i\mathbf W_o\in\R^{1\times r}.
\end{aligned}
\label{eq:company_initial}
\end{equation}
Firms with no observed evidence ($\M_i=\emptyset$) fall back to a learnable vector $\bh_{\mathrm{empty}}\in\R^{1\times r}$.

\subsubsection{Coverage-Aware Directed Relation Aggregation (\texorpdfstring{\(\operatorname{Propagate}\)}{Propagate})}
\label{sec:graph_structure}

We model corporate ties as a directed multigraph $\G=(\V,\E)$ over node set $\V$ ($|\V|=N$) with typed edges $e=(v_j,\rho,v_i)\in\E$ from sender $v_j$ to receiver $v_i$ spanning $R=5$ channels $\rho\in\{1,\ldots,R\}$: investor-to-investee, supplier-to-customer, their typed inverses, and bidirectional competition. At graph layer $k\in\{0,\ldots,K-1\}$, sender states $\bh_j^{(k)}\in\R^{1\times r}$ are transformed into edge messages $\bmess_e^{(k)}\in\R^{1\times r}$ via shared base weights $\mathbf W_{\mathrm{shared}}^{(k)}\in\R^{r\times r}$ plus a low-rank channel residual ($\mathbf A_\rho^{(k)}\in\R^{r\times s}$, $\mathbf B_\rho^{(k)}\in\R^{s\times r}$, rank $s\ll r$) to prevent overfitting on sparse channels:
\begin{equation}
 \begin{aligned}
 \bmess_e^{(k)}&=\bh_j^{(k)}\mathbf W_\rho^{(k)}\in\R^{1\times r},\\
 \mathbf W_\rho^{(k)}&=\mathbf W_{\mathrm{shared}}^{(k)}
                      +\mathbf A_\rho^{(k)}\mathbf B_\rho^{(k)}\in\R^{r\times r}.
 \end{aligned}
 \label{eq:relation_message}
\end{equation}
Within each nonempty channel $\rho$, incoming edges $\E_{i,\rho}^{-}=\{e=(v_j,\rho,v_i)\in\E\}$ are pooled separately via within-channel attention weights $\alpha_e^{(k)}\in(0,1]$ computed by MLP $f_{\mathrm{rel}}^{(k)}:\R^{2r+R+7}\to\R$:
\begin{equation}
\begin{aligned}
 \alpha_e^{(k)}
 &=\softmax_{e\in\E_{i,\rho}^{-}} f_{\mathrm{rel}}^{(k)}
   \Bigl(\bh_i^{(k)}\concat\bh_j^{(k)}\\
 &\qquad{}\concat\bo_i\concat\bo_j
         \concat\mathbf e_\rho\concat w_e\Bigr)\in(0,1],\\
 \mathbf u_{i,\rho}^{(k)}
 &=\sum_{e\in\E_{i,\rho}^{-}}b_e\alpha_e^{(k)}\bmess_e^{(k)}\in\R^{1\times r},
\end{aligned}
\label{eq:messages}
\end{equation}
where $\mathbf e_\rho\in\{0,1\}^{1\times R}$ is a one-hot channel indicator, $w_e\in\R$ is historical similarity for competition edges ($0$ otherwise), and $b_e\in\{0,1\}$ is an edge mask ($b_e=1$ during training/inference; $b_e=0$ for post-hoc masking analysis).

Next, let $d_i^{(\rho)}=|\E_{i,\rho}^{-}|\in\mathbb{Z}_{\ge 0}$ and $a_i^{(\rho)}=\mathbf{1}[d_i^{(\rho)}>0]\in\{0,1\}$ denote the incoming degree and presence indicator in channel $\rho$, forming $\mathbf d_i=[d_i^{(1)},\ldots,d_i^{(R)}]\in\mathbb{Z}_{\ge 0}^{1\times R}$ and $\mathbf a_i=[a_i^{(1)},\ldots,a_i^{(R)}]\in\{0,1\}^{1\times R}$, with active channel set $\mathcal R_i=\{\rho:a_i^{(\rho)}=1\}$. We concatenate the coverage features as $\mathbf v_i=[\bo_i\concat\mathbf a_i\concat\log(1+\mathbf d_i)]$. Available channel states $\mathbf u_{i,\rho}^{(k)}$ are fused via cross-channel weights $\zeta_i^{(k,\rho)}\in(0,1]$ parameterized by MLP $f_{\mathrm{mix}}^{(k)}:\R^{2r+3R+3}\to\R$:
\begin{equation}
\begin{aligned}
 \zeta_i^{(k,\rho)}
 &=\softmax_{\rho\in\mathcal R_i} f_{\mathrm{mix}}^{(k)}
   \bigl(\bh_i^{(k)}\concat\mathbf u_{i,\rho}^{(k)}\concat\mathbf v_i
         \concat\mathbf e_\rho\bigr),\\
 \bmess_i^{(k)}
 &=\sum_{\rho\in\mathcal R_i}\zeta_i^{(k,\rho)}\mathbf u_{i,\rho}^{(k)}\in\R^{1\times r},
\end{aligned}
\label{eq:relation_fusion}
\end{equation}
with $\bmess_i^{(k)}=\mathbf{0}\in\R^{1\times r}$ if $\mathcal R_i=\emptyset$. This normalization lets the model use degree as a feature without assigning a channel more mass merely because it has more neighbors. Finally, a receiver-conditioned update gate $\bg_i^{(k)}\in(0,1)^{1\times r}$ (with trainable $\mathbf W_g^{(k)}\in\R^{(2r+6)\times r}$ and $\mathbf b_g^{(k)}\in\R^{1\times r}$) updates the firm state while preserving own-company evidence:
\begin{align}
 \bg_i^{(k)}
 &=\sigma\!\Bigl([\bh_i^{(k)}\concat\bmess_i^{(k)}\concat\bo_i \notag\\
 &\qquad{}\concat\log(1+\mathbf n_i)]\mathbf W_g^{(k)}
       +\mathbf b_g^{(k)}\Bigr),\label{eq:gate}\\
 \bh_i^{(k+1)}
 &=\LN\!\left(\bh_i^{(k)}+\bg_i^{(k)}\odot\bmess_i^{(k)}\right)\in\R^{1\times r}.
 \label{eq:update}
\end{align}

\subsection{Risk Prediction, Optimization, and Attribution}
\label{sec:output}
\label{sec:optimization}

\paragraph{Terminal risk prediction.}
Let $\mathbf h_i^{\mathrm{dec}}=\mathbf X_{i,\mathrm{dec}}^{(L_{\mathrm{tot}})}\in\R^{1\times d}$ denote the final state of \texttt{[DEC]}. It incorporates the information written to \texttt{[COMP]} through subsequent causal attention. For $C_{\mathrm{cls}}$ classes, the prediction head computes
\begin{equation}
 \begin{aligned}
 \bp_i&=\softmax\!\left(\mathbf h_i^{\mathrm{dec}}\mathbf W_{\mathrm{cls}}+\mathbf b_{\mathrm{cls}}\right),\\
 \widehat y_i&=\arg\max_c p_{ic},
 \end{aligned}
 \label{eq:classifier}
\end{equation}
with $\mathbf W_{\mathrm{cls}}\in\R^{d\times C_{\mathrm{cls}}}$ and $\mathbf b_{\mathrm{cls}}\in\R^{1\times C_{\mathrm{cls}}}$. For Altman Z-score regression, a scalar head $\mathbf h_i^{\mathrm{dec}}\mathbf w_{\mathrm{reg}}+b_{\mathrm{reg}}$ predicts the standardized target. We invert the training-set standardization before computing errors on the original scale.

\paragraph{Training objective and parameter efficiency.}
For a mini-batch of target firms $\mathcal B\subseteq\{1,\ldots,N\}$, we minimize
\begin{equation}
 \mathcal L = \mathcal L_{\mathrm{task}}(\mathcal B) + \lambda_{\mathrm{align}}\mathcal L_{\mathrm{align}}\in\R,
 \label{eq:total_loss}
\end{equation}
where $\mathcal L_{\mathrm{task}}$ is cross-entropy for classification or mean squared error on standardized targets for regression. Only labels of training targets in $\mathcal B$ enter this term. The alignment term uses the verified pairs in $\mathcal U$ and has weight $\lambda_{\mathrm{align}}\ge 0$. We freeze the base VLM and train the financial encoder, graph adapter (including the alignment projections), company embedding, prediction head, and any enabled QLoRA parameters. No labels enter message passing.

\paragraph{Post-hoc relational attribution and grounded explanation.}
For binary classification, let $p_i=p_{i,c^\star}$ be the probability of the risk class and $z_i=\log[p_i/(1-p_i)]$ its log-odds, equivalently the difference between the two class logits. To assess an incoming edge or a set of edges $S$, we set $b_e=0$ for $e\in S$ at every graph layer and recompute the prediction. The evidence, attention domains and degree counts remain fixed~\cite{ying2019gnnexplainer}. We report intact minus masked values:
\begin{equation}
 \Delta z_{i,S}=z_i-z_i^{(-S)},\qquad \Delta p_{i,S}=p_i-p_i^{(-S)}.
 \label{eq:relation_contribution}
\end{equation}
A positive $\Delta z_{i,S}$ means that retaining the messages raises predicted risk. These shifts measure model sensitivity, not causal effects. After scoring, the frozen VLM can generate a report from dated evidence, the fixed prediction, and attribution records. Source identifiers allow each claim to be checked. Generated text enters neither the prediction sequence nor the training objective.

\subsection{Cached Execution and Complexity}
\label{sec:implementation}

\paragraph{Frozen prefix and online suffix.}
Let $\mathcal U$ contain the $B=|\mathcal B|$ targets and their distinct incoming neighbors within $K$ hops. We cache the prefix keys and values and the pooled text and image features at the input and selected depths. Exact reuse requires deterministic prefix computation with fixed parameters. In particular, the cached algorithm applies QLoRA updates only to the suffix, if enabled. If an update affects the prefix, the affected states must be recomputed.

Let $P_i$ count prefix positions, including any separate visual memory for an upper bound, and let $u=2$ denote the length of the \texttt{[COMP]}, \texttt{[DEC]} suffix. With dense attention, one pass over the archive and one online pass for the targets cost, respectively,
\[
\begin{aligned}
\mathcal C_{\rm pre}
 &=\mathcal C_{\rm vision}+
 O\!\left(L_{\rm tot}\sum_{i\in\V}(P_i d^2+P_i^2d)\right),\\
\mathcal C_{\rm suffix}
 &=O\!\left(L_{\rm tot}\sum_{i\in\mathcal B}
 [u d^2+u(P_i+u)d]\right).
\end{aligned}
\]
The online pass evaluates projections and feed-forward layers only at the two suffix positions. These positions still attend to the cached prefix.

\paragraph{Graph adapter.}
Let $U=|\mathcal U|$, $E$ be the number of edges in the batch subgraph, $A=\sum_{i\in\mathcal U}n_i$, and $J=|\Lambda|\geq1$. The financial encoder costs $\mathcal C_F$ once per batch. The initial alignment projections cost $O(Adr)$, and computing the alignment loss and counterpart summaries costs $O(Qr)$, where $Q$ counts the positive and negative pair evaluations and counterpart links. These computations are shared across insertion depths.

At each depth, projecting $A$ items and writing back $B$ target states costs $O((A+B)dr)$. With a fixed number of modalities and channels and MLP widths of order $r$, fusion and pooling cost $O(Ar^2)$ and $K$ propagation steps cost $O(K(U+E)r^2)$. Applying each low-rank residual in factored form and absorbing the initial projections into the $J$ projection terms gives
\begin{equation}
\begin{aligned}
 \mathcal C_G=\mathcal C_F+O\Bigl(&Qr+J\bigl[(A+B)dr\\
 &+\{A+K(U+E)\}r^2\bigr]\Bigr).
\end{aligned}
\label{eq:adapter_complexity}
\end{equation}

\paragraph{Total training cost.}
Backpropagation has the same asymptotic order as the forward pass. With output width $c=C_{\rm cls}$ for classification and $c=1$ for regression, the prediction head adds $O(Bdc)$. Thus, for $T$ batches,
\[
\begin{aligned}
 \mathcal C_{\rm step}&=O(\mathcal C_G+\mathcal C_{\rm suffix}+Bdc),\\
 \mathcal C_{\rm train}&=\mathcal C_{\rm pre}+\sum_{t=1}^{T}\mathcal C_{\rm step}^{(t)}.
\end{aligned}
\]
Algorithms~\ref{alg:camera} and~\ref{alg:adapter} describe the cached computation. Message masking and optional report generation occur only after prediction.

\begin{algorithm}[t]
\caption{CAMERA training step with cached evidence}
\label{alg:camera}
\footnotesize
\begin{algorithmic}[1]
\Require Labeled targets $\mathcal B$, evidence, $\G,\Lambda,K,\lambda_{\mathrm{align}}$, trainable parameters $\Theta$ as in Section~\ref{sec:optimization}
\Ensure Updated $\Theta$ with frozen base VLM
\Statex \textbf{Once:} For all firms, cache prefix keys and values at every attention layer and pooled text and image features at depths $\{0\}\cup\Lambda$.
\State $\mathcal U\gets\mathcal B\cup\N_K^-(\mathcal B)$; gather subgraph $\G_{\mathcal U}$ with all $b_e=1$
\State Encode financial records for $\mathcal U$ by Eq.~\eqref{eq:financial}
\State Form $\mathbf S_i$ and compute $\mathcal L_{\rm align}$, $\mathbf c_a$, and $\kappa_a$ on $\mathcal U$ by Eqs.~\eqref{eq:pair_loss}--\eqref{eq:counterpart_pool}
\State Collect item metadata, counterpart summaries and confidences in $\mathcal D_{\mathcal U}$
\For{$\ell\in\Lambda$}
    \State Stack financial and cached item states into $\mathbf X_{i,E}^{(\ell)}$ for $i\in\mathcal U$
    \State $\mathcal A_\ell\gets\{(\mathbf X_{i,E}^{(\ell)},\mathbf S_i,\bo_i,\mathbf n_i)\}_{i\in\mathcal U}$
    \State $\boldsymbol{\Delta}_{\mathcal B}^{(\ell)}\gets\operatorname{GraphAdapter}(\mathcal B,\mathcal A_\ell,\G_{\mathcal U},K,\mathcal D_{\mathcal U})$ \Comment{Alg.~\ref{alg:adapter}}
\EndFor
\State Process both suffix tokens for $\mathcal B$ using cached KV; add $\boldsymbol{\Delta}_{\mathcal B}^{(\ell)}$ to \texttt{[COMP]} after each $\ell\in\Lambda$ (Eq.~\eqref{eq:readback})
\State Predict from final \texttt{[DEC]} states (Section~\ref{sec:output})
\State $\mathcal L\gets\mathcal L_{\mathrm{task}}(\mathcal B)+\lambda_{\rm align}\mathcal L_{\rm align}$
\State $\Theta\gets\operatorname{Update}(\Theta,\nabla_\Theta\mathcal L)$

\end{algorithmic}
\end{algorithm}

\begin{algorithm}[!t]
\caption{Data-pattern-aware graph adapter at VLM depth $\ell$}
\label{alg:adapter}
\footnotesize
\begin{algorithmic}[1]
\Require Targets $\mathcal B$, states $\mathcal A_\ell$, subgraph $\G_{\mathcal U}$, depth $K$, metadata $\mathcal D_{\mathcal U}=\{(\mathbf c_a,\kappa_a,\delta_{ia}^{(m)},\boldsymbol{\eta}_{ia})\}_{i,m,a}$
\Ensure $\boldsymbol{\Delta}_{\mathcal B}^{(\ell)}=\{\boldsymbol{\Delta}_i^{(\ell)}\}_{i\in\mathcal B}$
\State $\mathbf Z_i \gets \mathbf X_{i,E}^{(\ell)}\mathbf W_{\downarrow}^{(\ell)}$, $\forall i\in\mathcal U$ \Comment{Eq.~\eqref{eq:context_projection}}
\Statex \textit{Selective cross-modal fusion ($\operatorname{Fuse}$):}
\ForAll{$i\in\mathcal U$, $m\in\M_i$, $a\in\D_i^{(m)}$}
    \State Compute $\mathbf g_a^{\mathrm{fuse}}$ via Eq.~\eqref{eq:fusion_gate}
    \State $\widetilde{\mathbf z}_{ia}^{(m)} \gets \LN\!\bigl(\mathbf z_{ia}^{(m)}+\bs_{ia}^{(m)}+\kappa_a\mathbf g_a^{\mathrm{fuse}}\odot\mathbf c_a+\phi_m(\delta_{ia}^{(m)})\bigr)$ (Eq.~\eqref{eq:evidence_state})
\EndFor
\Statex \textit{Missingness-aware hierarchical pooling ($\operatorname{Pool}$):}
\ForAll{$i\in\mathcal U$}
    \If{$\M_i = \emptyset$}
        \State $\bh_i^{(0)} \gets \bh_{\mathrm{empty}}$
    \Else
        \State $\bh_i^{(m)} \gets \sum_{a\in\D_i^{(m)}}\beta_{ia}^{(m)}\widetilde{\mathbf z}_{ia}^{(m)}$, $\forall m\in\M_i$ \Comment{Eq.~\eqref{eq:evidence_pool}}
        \State $\bh_i^{(0)} \gets \sum_{m\in\M_i}\gamma_i^{(m)}\bh_i^{(m)} + \bo_i\mathbf W_o$ \Comment{Eq.~\eqref{eq:company_initial}}
    \EndIf
\EndFor
\Statex \textit{Coverage-aware directed relation propagation ($\operatorname{Propagate}$):}
\For{$k = 0,\ldots,K-1$}
    \State $\bmess_e^{(k)}\gets\bh_j^{(k)}\mathbf W_{\rm shared}^{(k)}+(\bh_j^{(k)}\mathbf A_\rho^{(k)})\mathbf B_\rho^{(k)}$, $\forall e=(v_j,\rho,v_i)$
    \ForAll{$i\in\mathcal U$}
        \State $\mathbf u_{i,\rho}^{(k)} \gets \sum_{e\in\E_{i,\rho}^{-}} b_e\alpha_e^{(k)}\bmess_e^{(k)}$, $\forall \rho\in\mathcal R_i$ \Comment{Eq.~\eqref{eq:messages}}
        \State $\bmess_i^{(k)} \gets \sum_{\rho\in\mathcal R_i}\zeta_i^{(k,\rho)}\mathbf u_{i,\rho}^{(k)}$ ($\bzero$ if $\mathcal R_i=\emptyset$) \Comment{Eq.~\eqref{eq:relation_fusion}}
        \State $\bg_i^{(k)}$ from Eq.~\eqref{eq:gate}; $\bh_i^{(k+1)} \gets \LN\!\bigl(\bh_i^{(k)}+\bg_i^{(k)}\odot\bmess_i^{(k)}\bigr)$ \mbox{(Eq.~\eqref{eq:update})}
    \EndFor
\EndFor
\State $\boldsymbol{\Delta}_i^{(\ell)} \gets \bh_i^{(K)}\mathbf W_{\uparrow}^{(\ell)}$, $\forall i\in\mathcal B$ \Comment{Eq.~\eqref{eq:readback}}
\State \Return $\boldsymbol{\Delta}_{\mathcal B}^{(\ell)}$
\end{algorithmic}
\end{algorithm}

\section{Experiments}
\setlength{\textfloatsep}{9pt plus 2pt minus 2pt}
\setlength{\floatsep}{7pt plus 2pt minus 2pt}
\setlength{\intextsep}{8pt plus 2pt minus 2pt}
\captionsetup[figure]{font=footnotesize,skip=4pt}
\captionsetup[table]{font=footnotesize,skip=4pt}
\label{sec:experiments}

\subsection{Experimental Setup}
\label{sec:us_experiment_setup}

\paragraph{Tasks, data, and splits.}
We evaluate CAMERA on U.S.-listed firms, using 2023--2024 evidence to predict FY2025 going-concern flags (\textbf{Classification}) and continuous Altman Z-scores (\textbf{Regression}). Each task uses a fixed company-level train/validation/test split. Graph evaluation is transductive; supervision uses training labels only, and preprocessing is fitted exclusively on training firms. Appendix~\ref{app:data_preprocessing} describes the evidence window, graph and task-specific partitions.

\paragraph{Baselines and implementation.}
We compare Logistic/Linear Regression, Random Forest, and XGBoost with financial inputs (\emph{Fin}) and their text/image-augmented counterparts (\emph{Fin+TV}), alongside GATv2, R-GCN~\cite{schlichtkrull2018rgcn}, Graph4MM~\cite{ning2025graph4mm}, KT-GNN~\cite{bi2023silent}, and TH-GNN~\cite{bi2022company}. Tables~\ref{tab:us_main_results} and~\ref{tab:us_going_concern_ablation} report mean test metrics across three seeds on the same splits. Task-specific hyperparameters are given in Appendix~\ref{app:baseline_hyperparameters}, Table~\ref{tab:baseline_hyperparameters}.

\paragraph{Metrics.}
For going-concern classification we report ROC--AUC and P@60\%R, the maximum precision on the test precision--recall curve at recall of at least 60\%. We also report recall under two separate constraints: a review budget of the top $K$ firms, or a cap on the false-positive rate (FPR). For Z-score regression, mean absolute error (MAE) measures average error, whereas median absolute error (MedAE) is less sensitive to extreme scores.

\subsection{Main Risk Prediction Results}
\label{sec:us_main_results}

\begin{figure}[t]
    \centering
    \includegraphics[width=\columnwidth]{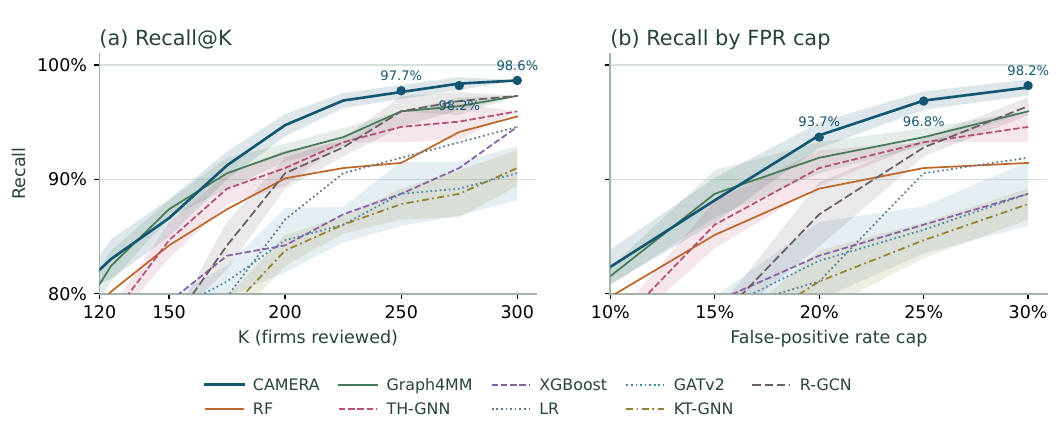}
   \caption{FY2025 going-concern recall by review budget (left) and FPR cap (right).
Labeled CAMERA points and stochastic baseline curves show means across three seeds.
RF, LR, and XGBoost use Fin+TV.
}
    \label{fig:us_going_concern_recall}
\end{figure}

Table~\ref{tab:us_main_results} summarizes performance on going-concern classification and Altman Z-score regression, while Figure~\ref{fig:us_going_concern_recall} plots going-concern classification recall across review budgets and false-positive caps.

\paragraph{Going-concern risk classification.}
CAMERA achieves the highest P@60\%R ($0.6430\,\mbox{\tiny\color{black!55}\itshape\textpm\,0.019}$), followed by RF (Fin+TV) at $0.6250\,\mbox{\tiny\color{black!55}\itshape\textpm\,0.000}$, and attains the highest ROC--AUC ($0.9337\,\mbox{\tiny\color{black!55}\itshape\textpm\,0.002}$). As shown in Figure~\ref{fig:us_going_concern_recall},
CAMERA achieves mean recalls of 97.7\%, 98.2\%, and
98.6\% at review budgets of 250, 275, and 300 firms,
respectively. Under FPR caps of 20\%, 25\%, and 30\%,
it achieves recalls of 93.7\%, 96.8\%, and 98.2\%,
respectively. CAMERA maintains the highest mean recall
among the displayed baselines across review budgets
from 200 to 300 firms and FPR caps from 20\% to 30\%.

\paragraph{Altman Z-score regression.}
CAMERA achieves the lowest MAE (9.4719) and MedAE (2.9334). The errors decrease by $2.4\%$ and $5.3\%$ relative to RF (Fin), and by $10.0\%$ and $36.9\%$ relative to Graph4MM (Table~\ref{tab:us_main_results}).

Across both tasks, CAMERA achieves the best performance. Notably, generic graph models (GATv2, R-GCN) and even silent-node-aware KT-GNN underperform simple Random Forest baselines on both tasks, indicating that naive message passing over sparse, unevenly covered corporate graphs dilutes firm-level signals. By contrast, CAMERA's missingness-aware pooling and coverage-aware channel decoupling convert noisy relational structure into consistent gains over both tabular and graph baselines, enabling a deep learning architecture to outperform classical machine-learning models even under sparse signals and limited data.

\begin{table}[t]
\centering
\caption{FY2025 test performance averaged over three seeds. \mbox{LR} and Linear denote logistic and linear regression, respectively. Bold and underlined indicate the best and second-best mean in each column.}
\label{tab:us_main_results}
\footnotesize
\newcommand{\usstd}[1]{%
  \,{\tiny\color{black!55}\itshape\textpm\,#1}}
\setlength{\tabcolsep}{1pt}
\renewcommand{\arraystretch}{1.06}
\resizebox{\columnwidth}{!}{%
\begin{tabular}{@{}lrrrr@{}}
\toprule
& \multicolumn{2}{c}{\textbf{Going concern}}
& \multicolumn{2}{c}{\textbf{Z-score}} \\
\cmidrule(lr){2-3} \cmidrule(lr){4-5}
Model & P@60\%R\,\(\uparrow\)
& ROC--AUC\,\(\uparrow\)
& MAE\,\(\downarrow\)
& MedAE\,\(\downarrow\) \\
\midrule
LR / Linear (Fin)
& 0.5625\usstd{0.000}
& 0.9080\usstd{0.000}
& 9.8393\usstd{0.000}
& 3.7062\usstd{0.000} \\

RF (Fin)
& 0.6221\usstd{0.000}
& \underline{0.9294}\usstd{0.000}
& \underline{9.7068}\usstd{0.000}
& \underline{3.0983}\usstd{0.000} \\

XGBoost (Fin)
& 0.5825\usstd{0.000}
& 0.9230\usstd{0.000}
& 11.5316\usstd{0.000}
& 3.2769\usstd{0.000} \\

\addlinespace[2pt]
LR / Linear (Fin+TV)
& 0.5114\usstd{0.000}
& 0.8933\usstd{0.000}
& 10.8715\usstd{0.000}
& 5.3643\usstd{0.000} \\

RF (Fin+TV)
& \underline{0.6250}\usstd{0.000}& 0.9162\usstd{0.000}
& 9.8397\usstd{0.000}
& 3.1989\usstd{0.000} \\

XGBoost (Fin+TV)
& 0.5611\usstd{0.000}
& 0.9032\usstd{0.000}
& 10.5946\usstd{0.000}
& 3.7158\usstd{0.000} \\

\addlinespace[2pt]
GATv2
& 0.4731\usstd{0.010}
& 0.8750\usstd{0.009}
& 11.8561\usstd{0.360}
& 5.5282\usstd{0.469} \\

R-GCN
& 0.4314\usstd{0.010}
& 0.8902\usstd{0.002}
& 11.0603\usstd{0.024}
& 5.0030\usstd{0.307} \\

Graph4MM
& 0.6045\usstd{0.023}
& 0.9218\usstd{0.002}
& 10.5299\usstd{0.525}
& 4.6512\usstd{1.429} \\

KT-GNN
& 0.4587\usstd{0.020}
& 0.8682\usstd{0.007}
& 11.8563\usstd{0.448}
& 5.4578\usstd{0.632} \\

TH-GNN
& 0.5682\usstd{0.014}
& 0.9093\usstd{0.002}
& 11.3043\usstd{0.135}
& 5.8145\usstd{0.800} \\

\midrule
CAMERA (ours)
& \textbf{0.6430}\usstd{0.019}
& \textbf{0.9337}\usstd{0.002}
& \textbf{9.4719}\usstd{0.003}
& \textbf{2.9334}\usstd{0.025} \\
\bottomrule
\end{tabular}%
}
\end{table}

\subsection{Ablation Study}
\label{sec:us_going_concern_ablation}

We compare CAMERA with five ablations on the same 699 going-concern test firms. The variants remove news text or images, omit verified text--image links, replace hierarchical pooling with flat pooling, or replace the VLM with a standalone graph model.

\begin{table}[t]
\centering
\caption{Going-concern ablations (699 test firms). Bold and underline mark the best and second-best results.}
\label{tab:us_going_concern_ablation}
\footnotesize
\newcommand{\usstd}[1]{%
  \,{\tiny\color{black!55}\itshape\textpm\,#1}}
\setlength{\tabcolsep}{2pt}
\renewcommand{\arraystretch}{1.06}
\begin{tabular}{@{}lrr@{}}
\toprule
Variant & P@60\%R\(\uparrow\) & ROC--AUC\,\(\uparrow\) \\
\midrule
Unpaired archive
& 0.6198\usstd{0.014}
& 0.9174\usstd{0.002} \\

Flat evidence pooling
& 0.5971\usstd{0.016}
& \underline{0.9271}\usstd{0.001} \\

No images
& 0.5719\usstd{0.026}
& 0.9193\usstd{0.001} \\

No text
& \underline{0.6209}\usstd{0.024}
& 0.8959\usstd{0.002} \\

Standalone graph
& 0.5848\usstd{0.021}
& 0.9063\usstd{0.001} \\

\midrule
CAMERA
& \textbf{0.6430}\usstd{0.019}
& \textbf{0.9337}\usstd{0.002} \\
\bottomrule
\end{tabular}
\end{table}

\begin{figure}[t]
\centering
\includegraphics[width=\columnwidth]{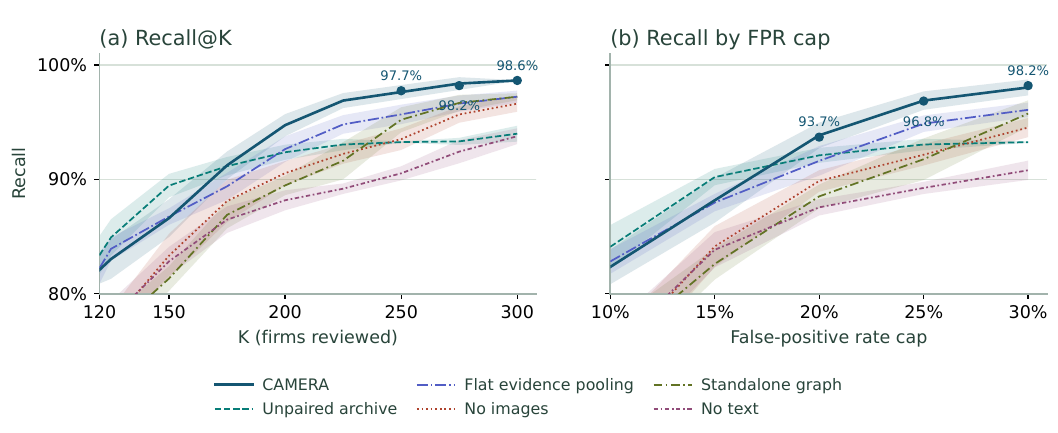}
\caption{Going-concern recall by review budget and FPR cap for CAMERA and five ablations.
Lines show mean recall across three training seeds, and bands show $\pm 1$ sample standard deviation.}
\label{fig:us_ablation_recall}
\end{figure}

Table~\ref{tab:us_going_concern_ablation} and
Figure~\ref{fig:us_ablation_recall} evaluate the
contributions of individual modalities and
architectural components on the 699 going-concern
test firms. Full CAMERA achieves the highest
P@60\%R and ROC--AUC and maintains a recall
advantage at larger review budgets and higher
FPR caps. First, \textbf{visual and textual evidence provide
complementary distress signals:} removing imagery
(\textit{No images}) produces the largest decline in
P@60\%R
(0.6430{\tiny\color{black!55}\itshape\textpm\,0.019}
$\rightarrow$
0.5719{\tiny\color{black!55}\itshape\textpm\,0.026}),
whereas removing textual evidence (\textit{No text})
causes the largest reduction in ROC--AUC
(0.9337{\tiny\color{black!55}\itshape\textpm\,0.002}
$\rightarrow$
0.8959{\tiny\color{black!55}\itshape\textpm\,0.002}).
These results highlight the complementary contributions
of imagery to precision under a recall constraint
and text to overall risk discrimination. Second, \textbf{pretrained VLM adaptation enhances
multimodal risk prediction:} replacing the VLM
with frozen BGE and ResNet-18 graph features
(\textit{Standalone graph}) reduces ROC--AUC
(0.9337{\tiny\color{black!55}\itshape\textpm\,0.002}
$\rightarrow$
0.9063{\tiny\color{black!55}\itshape\textpm\,0.001}),
highlighting the benefit of the integrated
VLM-based architecture. Third, \textbf{missingness-aware hierarchical
pooling improves evidence integration:}
replacing hierarchical pooling with a company-level
mean (\textit{Flat evidence pooling}) reduces P@60\%R
(0.6430{\tiny\color{black!55}\itshape\textpm\,0.019}
$\rightarrow$
0.5971{\tiny\color{black!55}\itshape\textpm\,0.016}),
highlighting the advantage of hierarchical attention
pooling over flat averaging. Fourth, \textbf{compact verified correspondences sharpen fusion and prevent early recall saturation}: removing the 51 verified article--image pairs (\emph{Unpaired archive}) lowers ROC--AUC ($0.9337\,\mbox{\tiny\color{black!55}\itshape\textpm\,0.002} \to 0.9174\,\mbox{\tiny\color{black!55}\itshape\textpm\,0.002}$). Across three training seeds, CAMERA reaches $98.2\%$ recall at $K{=}275$, and $93.7\%$ and $98.2\%$ recall at FPR caps of $20\%$ and $30\%$, respectively (Figure~\ref{fig:us_ablation_recall}).

\subsection{Mechanism Verification and Case Analysis}
\label{sec:us_explanation}

We examine one fitted going-concern checkpoint. The following diagnostics describe its predictions, not averages over runs. We use deterministic hashing within eligibility groups for the 30-firm cohort and Cases~A and~C. Case~B illustrates a difference between the most heavily weighted channel and the one with the most links. We use $\alpha$ for neighbor attention, $\zeta$ for channel weight, and $\Delta p,\Delta z$ for intact minus masked predictions (Eq.~\eqref{eq:relation_contribution}).

\begin{figure}[t]
\centering
\includegraphics[width=.485\linewidth,trim=0 33bp 0 40bp,clip]{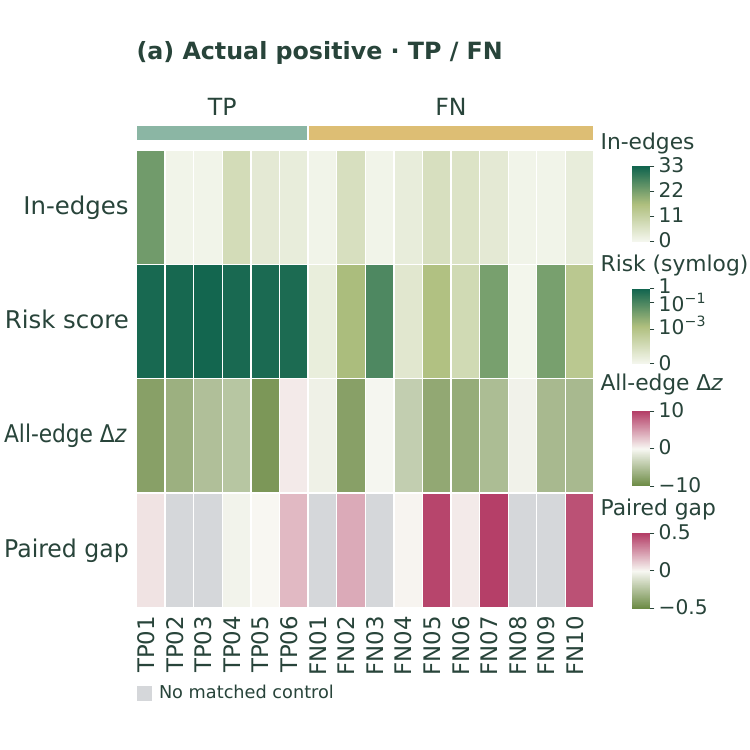}\hfill
\includegraphics[width=.485\linewidth,trim=0 33bp 0 40bp,clip]{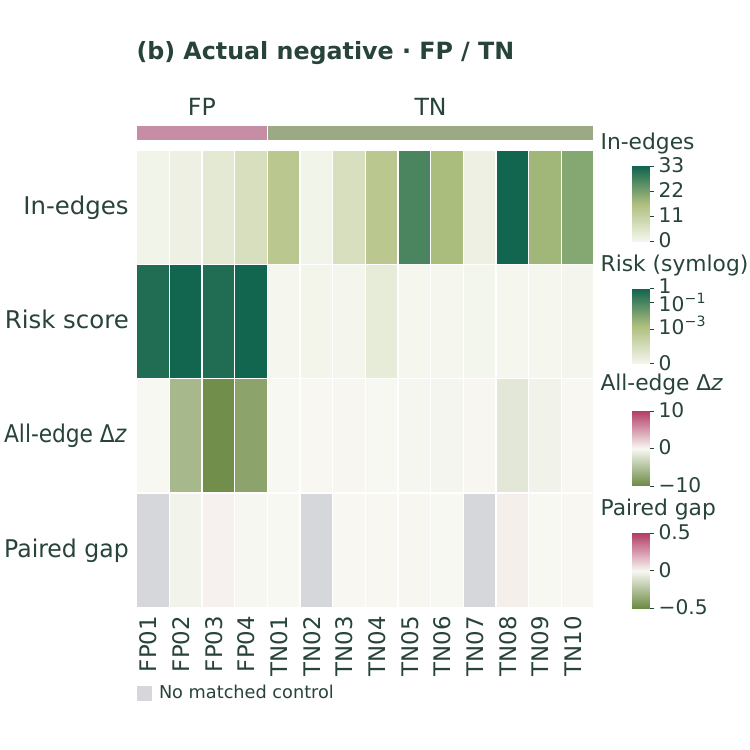}
\caption{Cohort-level masking responses across 30 sampled FY2025 test firms, grouped by actual positives (left: TP, FN) and negatives (right: FP, TN). Sequential green scales show magnitude; diverging scales encode signed shifts (olive: negative; rose: positive). A positive paired gap indicates a larger $|\Delta z|$ for the top-weighted edge than its same-channel control (gray: no matched control).}
\label{fig:us_cohort_masking}
\end{figure}

\paragraph{1. Cohort-level masking sensitivity.}
Across 30 outcome-stratified test firms (Figure~\ref{fig:us_cohort_masking}), masking all incoming messages yields a median $|\Delta z|$ of $2.6266$ and flips 5 decisions at the $0.5$ threshold, confirming that graph propagation materially shapes risk predictions. Among the 21 firms with a matched same-channel control edge, masking the top-weighted edge induces a larger $|\Delta z|$ than its control in 15 cases (median paired gap $+0.0040$), suggesting that edge attention often identifies influential messages, although the ordering does not always agree with masking sensitivity.

\begin{figure}[t]
\centering
\includegraphics[width=\columnwidth]{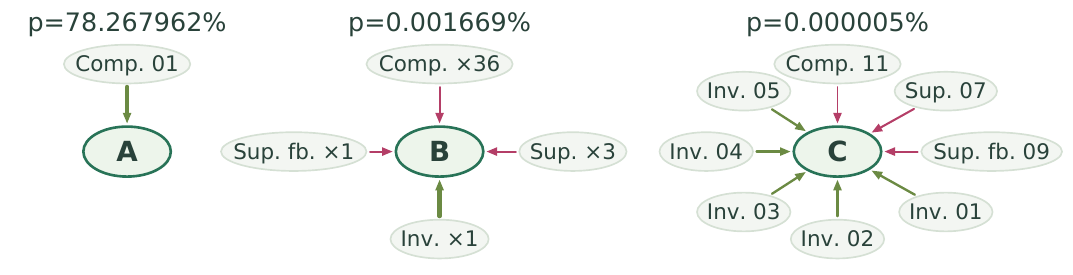}
\caption{Directed incoming messages in correctly classified going-concern cases ($p$: intact risk probability). Panels~A and~C show selected individual messages; panel~B groups messages by channel with link counts marked. Line width scales with message/channel weight; green indicates risk-lowering messages ($\Delta z < 0$) and rose indicates risk-raising messages ($\Delta z > 0$).}
\label{fig:us_case_relations}
\end{figure}

\begin{figure}[t]
\centering
\includegraphics[width=.485\linewidth,trim=0 33bp 0 40bp,clip]{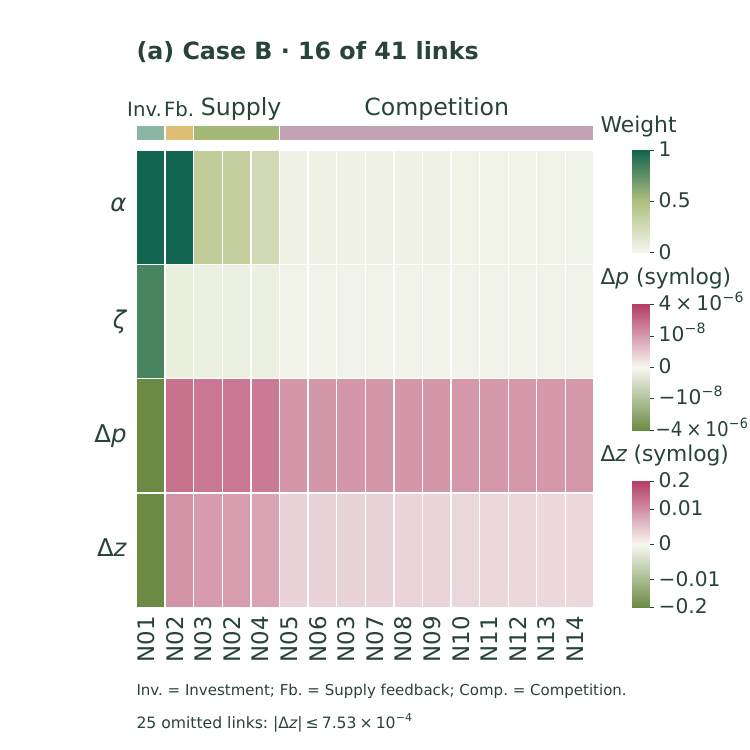}\hfill
\includegraphics[width=.485\linewidth,trim=0 33bp 0 40bp,clip]{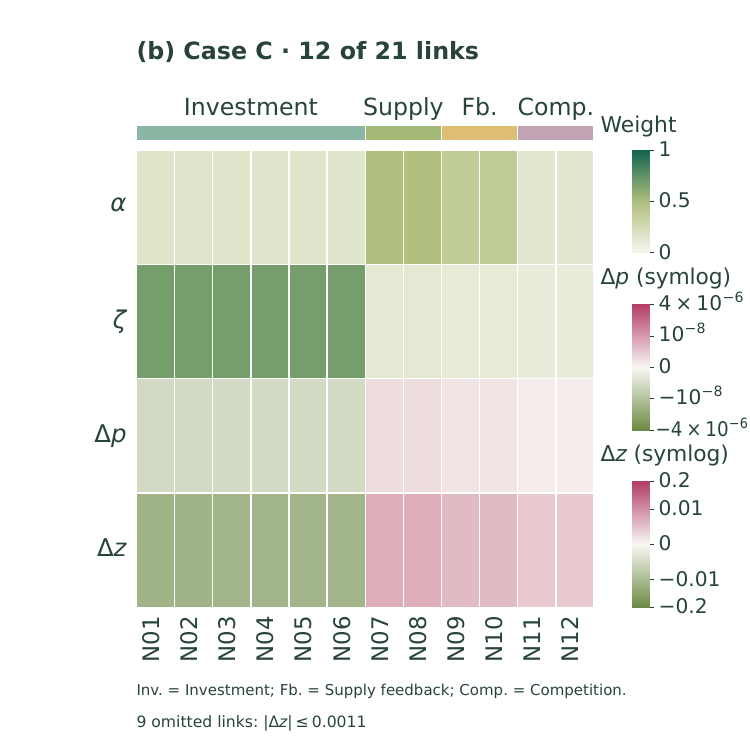}
\caption{Top single-message masking responses for Case~B (left: 16/41 links; rest $|\Delta z|\le 7.53\times 10^{-4}$) and Case~C (right: 12/21; rest $|\Delta z|\le 0.0011$). Inv., Fb., Comp.\ denote investment, supply feedback, competition; sequential green shows magnitude, and olive/rose encode negative/positive shifts.}
\label{fig:us_case_edges}
\end{figure}

\paragraph{2. Coverage-aware channel decoupling and multimodal propagation.}
Case~B illustrates why link count and channel weight must be distinguished (Table~\ref{tab:case_channels}, Figures~\ref{fig:us_case_relations}--\ref{fig:us_case_edges}). Competition accounts for 36 of 41 links but receives only 0.034 of the channel weight. The sole investment link receives 0.828 and lowers the risk log-odds by 0.1978. In Case~C, six investment links receive a combined channel weight of 0.683, compared with 0.094 for eight competition links. The response to masking all channels need not equal the sum of their individual responses because the remaining computation is nonlinear.

Case~A has no image and only one incoming message, from a competitor with visual evidence (\texttt{A-N01}, $\alpha=\zeta=1$). Retaining this message lowers the risk log-odds by 6.4892 and the risk probability by 0.2169 relative to masking it. This intervention measures the contribution of the competitor's entire message; it does not isolate the image component.

\begin{table}[t]
\centering
\caption{Channel-level and joint masking responses for Cases~A--C.}
\label{tab:case_channels}
\footnotesize
\setlength{\tabcolsep}{3.5pt}
\begin{tabular}{@{}lrrr@{}}
\toprule
Intervention & $\zeta$ & $\Delta p$ & $\Delta z$ \\
\midrule
\multicolumn{4}{@{}l}{\textit{Case A (1 incoming link; $\alpha=1.000$ for A-N01)}} \\
A-N01 Competition / All messages & 1.000 & $-0.2169$ & $-6.4892$ \\
\midrule
\multicolumn{4}{@{}l}{\textit{Case B (41 incoming links total)}} \\
Investment (1 link) & 0.828 & $-3.65\times 10^{-6}$ & $-0.1978$ \\
Supply feedback (1 link) & 0.075 & $+1.46\times 10^{-7}$ & $+0.0088$ \\
Supply (3 links) & 0.063 & $+1.27\times 10^{-7}$ & $+0.0077$ \\
Competition (36 links) & 0.034 & $+8.56\times 10^{-8}$ & $+0.0051$ \\
All messages & -- & $-0.2294$ & $-9.7887$ \\
\midrule
\multicolumn{4}{@{}l}{\textit{Case C (21 incoming links total)}} \\
Investment (6 links) & 0.683 & $-1.44\times 10^{-9}$ & $-0.0301$ \\
Supply (3 links) & 0.122 & $+1.74\times 10^{-10}$ & $+0.0037$ \\
Supply feedback (4 links) & 0.101 & $+1.21\times 10^{-10}$ & $+0.0026$ \\
Competition (8 links) & 0.094 & $+1.29\times 10^{-10}$ & $+0.0027$ \\
All messages & -- & $-1.08\times 10^{-8}$ & $-0.2061$ \\
\bottomrule
\end{tabular}
\end{table}

\begin{figure}[!htb]
\centering
\includegraphics[width=.485\linewidth]{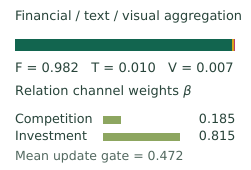}\hfill
\includegraphics[width=.485\linewidth]{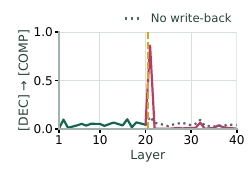}
\caption{Case~D aggregation and self-attention. Left: modality/channel weights and mean update gate. In this panel, $T$ denotes text ($C$ in the main text) and $\beta$ denotes the channel weight ($\zeta$ in Eq.~\eqref{eq:relation_fusion}). Right: \texttt{[DEC]}$\to$\texttt{[COMP]} self-attention under intact vs.\ zeroed graph updates; dashed line marks layer-20 write-back.}
\label{fig:us_case_d_attention}
\end{figure}

\paragraph{3. Write-back uptake and cross-layer attention transfer.}
Immediately after layer-20 write-back, \texttt{[DEC]} directs $76.3\%$--$84.6\%$ of its head-averaged self-attention to \texttt{[COMP]} at layer~21 across Cases~A--C before tapering below $0.4\%$ by layer~40, while Case~C retains visual cross-attention at layer~39 (Table~\ref{tab:case_attention}). In Case~D, enabling write-back increases layer-21 \texttt{[DEC]}$\to$\texttt{[COMP]} attention from $12.6\%$ (zeroed update) to $86.3\%$ (Figure~\ref{fig:us_case_d_attention}), showing that the update changes attention at the next layer. Case~D was selected for the most balanced modality weights among 155 eligible firms with all three modalities and multiple channels. Even in this case, the financial weight is 0.982. Attention describes information allocation; masking measures changes in the score.

\paragraph{4. Source-grounded, verifiable case explanations.}
Conditioned on the fixed risk score (\texttt{[S01]}), top relational attribution (\texttt{[R01]}), and dated evidence (\texttt{[E01]}), the frozen VLM generates auditable summaries---for \textbf{Case~A}: \emph{``CAMERA assigned a positive prediction with a risk score of 0.782680 [S01]. The strongest single incoming competition message lowered the risk logit by 6.4892 [R01]. The archived ROA feature was -2.768 in the record available on 2024-09-30 [E01].''} \textbf{Cases~B} and~\textbf{C} mirror this schema for low-risk predictions ($1.67\times 10^{-5}$, $4.72\times 10^{-8}$), citing individual investment messages ($\Delta z=-0.1978$ and $-0.0140$, respectively) and dated ROA records ($-1.15$ on 2023-03-01; $0.1731$ on 2024-12-19). In Case~C, masking all six investment links together yields $\Delta z=-0.0301$, distinct from the single-link effect.

\begin{table}[!htb]
\centering
\caption{Decision-query attention averaged over heads after layer-20 write-back.}
\label{tab:case_attention}
\footnotesize
\setlength{\tabcolsep}{4pt}
\begin{tabular}{@{}lrrrr@{}}
\toprule
Case & Layer & \texttt{[DEC]}$\to$\texttt{[COMP]} & Images & Visual peak \\
\midrule
A & 21 & 0.7626 & -- & -- \\
A & 40 & 0.0012 & -- & -- \\
B & 21 & 0.7933 & -- & -- \\
B & 40 & 0.0004 & -- & -- \\
C & 21 & 0.8457 & -- & -- \\
C & 39 & -- & 13 & 0.0836 \\
C & 40 & 0.0033 & -- & -- \\
\bottomrule
\end{tabular}
\end{table}

\section{Conclusion}
\label{sec:conclusion}

We introduced \textbf{CAMERA} to harness non-redundant distress cues from corporate imagery despite visual sparsity, unverified cross-modal links, and skewed relational degrees. Adapting a pretrained VLM via LoRA under scarce labels, CAMERA couples selective cross-modal alignment, missingness-aware hierarchical pooling, and coverage-aware channel-decoupled graph propagation to fuse sparse imagery with financial ratios, news, and inter-firm networks. On fixed U.S.\ FY2025 benchmarks, CAMERA leads on the primary metrics for going-concern classification and Altman Z-score regression. The screening curves show a consistent recall advantage at larger review budgets and higher FPR caps, while ablations and mechanistic diagnostics confirm faithful multimodal and relational attribution. Extending CAMERA beyond a single U.S.\ horizon to broader experimental settings, international markets, larger corporate universes, and wider risk-management scenarios remains a promising avenue for future work.

\section*{Acknowledgments}
\noindent\cameraawardnote

\bibliographystyle{CAMERA-Reference-Format}
\bibliography{references}

\appendix

\medskip
\section{U.S.\ Benchmark Preprocessing and Evaluation}
\label{app:data_preprocessing}

\paragraph{Evidence window and targets.}
Both U.S.\ benchmarks use evidence from January 1, 2023 through December 31, 2024 (UTC+8) to predict FY2025 outcomes. Dated financial releases and news articles are filtered by availability timestamps, with item age normalized to the two-year window. We retain only images publicly available by December 31, 2024, to prevent temporal information leakage. The company graph combines 2023--2024 supply-chain and competition records with the year-end 2024 investment snapshot (edge-level public disclosure dates remain unverified). Going-concern targets use Audit Analytics flags; regression targets use continuous Audit Analytics AQRM Altman Z-scores~\cite{audit_analytics_aqrm}.

\paragraph{Graph and task partitions.}
The descriptive archive in Section~\ref{sec:preliminary} covers 3{,}851 firms and counts unordered pairs for relation statistics. The prediction graph contains 3{,}514 firms and 57{,}120 directed, typed edges. Label availability defines a separate cohort for each task: 3{,}496 firms for going concern and 2{,}828 for Z-score regression. We split each cohort independently by firm, stratifying the classification split by outcome (Table~\ref{tab:temporal_windows}). Each firm's records stay in one partition per task. Graph propagation can cross partitions, but the supervised loss uses only the training firms' labels.

\paragraph{Representations.}
Scaling, baseline imputation and modality PCA use training firms only. The going-concern archive contains 51 verified article--image pairs. CAMERA averages the states in each visual span to obtain one vector per image before aggregating images within each firm.

\begin{table}[h]
\centering
\caption{FY2025 task partitions. Positives are firms flagged for going concern.}
\label{tab:temporal_windows}
\normalsize
\setlength{\tabcolsep}{3pt}
\addtolength{\tabcolsep}{-1pt}
\renewcommand{\arraystretch}{1.1}
\begin{tabular*}{\linewidth}{@{\extracolsep{\fill}}lrrrr@{}}
\toprule
\textbf{Split} & \textbf{Share} & \textbf{Going concern}
& \textbf{Positives} & \textbf{Z-score} \\
\midrule
Training   & 70\%  & 2{,}447 & 257 & 1{,}980 \\
Validation & 10\%  & 350     & 37  & 283     \\
Test       & 20\%  & 699     & 74  & 565     \\
\midrule
Total      & 100\% & 3{,}496 & 368 & 2{,}828 \\
\bottomrule
\end{tabular*}
\end{table}

\section{Model Hyperparameters}
\label{app:baseline_hyperparameters}

\begin{table}[t]
\centering
\caption{Hyperparameters for going-concern classification (C) and Altman Z-score regression (R).}
\label{tab:baseline_hyperparameters}
\normalsize
\renewcommand{\tabularxcolumn}[1]{m{#1}}
\resizebox{\columnwidth}{!}{%
\begin{minipage}{30em}
\centering
\setlength{\tabcolsep}{2.5pt}
\renewcommand{\arraystretch}{1.06}

\textbf{(a) Tabular baselines}\par\vspace{2pt}
\begin{tabularx}{\linewidth}{@{}lcc>{\raggedright\arraybackslash}X@{}}
\toprule
\textbf{Model} & \textbf{Task} & \textbf{$T$/Dep.} & \textbf{Key settings (shared / task-specific)} \\
\midrule
Log.\ Reg. & C & -- & L-BFGS, $C{=}1$, tol $10^{-5}$, $\le 2\text{k}$ it., bal. \\
\addlinespace[1.5pt]
Lin.\ Reg. & R & -- & OLS with intercept \\
\addlinespace[1.5pt]
RF & C, R & 250/$\infty$ & min\_leaf $2$; C: $\sqrt{d}$, bal.; R: all $d$ \\
\addlinespace[1.5pt]
XGBoost & C, R & 500/4 & hist., $\eta{=}0.05$, sub $0.8/0.8$, $L_2{=}1$; C: log-loss, inv-freq; R: sq.\ err. \\
\bottomrule
\end{tabularx}

\vspace{6pt}
\textbf{(b) Graph baselines and CAMERA}\par\vspace{2pt}
\begin{tabularx}{\linewidth}{@{}lcccccc>{\raggedright\arraybackslash}X@{}}
\toprule
\textbf{Model} & \textbf{$d_h$} & \textbf{$K$($H$)} & \textbf{Drop} & \textbf{Ep} & \textbf{$\eta$} & \textbf{WD} & \textbf{Losses (C / R) \& specifics} \\
\midrule
GATv2 & 128 & 2(4) & 0.3 & 15 & 1e-3 & 1e-4 & FG (R); \mbox{CE / std-MSE} \\
\addlinespace[1.5pt]
R-GCN & 128 & 2 & 0.3 & 15 & 1e-3 & 1e-4 & FG (R); $R{=}5$; \mbox{CE / std-MSE} \\
\addlinespace[1.5pt]
Graph4MM & 128 & 2(4) & 0.3 & 15 & 1e-3 & 1e-4 & Q-Former, $Q{=}2$, $T_{\mathrm{diff}}{=}4$, $\alpha{=}0.1$, chk $1/4$; \mbox{CE / std-MSE} \\
\addlinespace[1.5pt]
KT-GNN & 128 & 2 & 0.3 & 15 & 1e-3 & 1e-4 & $T_{\mathrm{comp}}{=}4$, $\lambda_{\mathrm{tr}}{=}\lambda_{\mathrm{dc}}{=}1$; \mbox{CE+KL / d-MSE+KL} \\
\addlinespace[1.5pt]
TH-GNN & 64 & 2+2 & 0.5 & 15 & 3e-3 & 5e-3 & 2 GIN + 2 glob., 2-hop inv., $\lambda_{\mathrm{cl}}{=}0.01$, $\tau{=}0.07$; \mbox{CE+CL / std-MSE+CL} \\
\midrule
\textbf{CAMERA} & $r{=}128$ & 1 & -- & 3 & 1e-4 & -- & QLoRA ($r_{\rm L}{=}8$, $\alpha{=}16$), \mbox{ctx $16\text{k}$}, $B{=}1$, $\lambda_{\rm align}{=}0.1$, $s{=}8$, $\tau{=}0.07$; \mbox{CE / std-MSE} \\
\bottomrule
\end{tabularx}
\end{minipage}%
}
\par\vspace{3pt}
\scriptsize
\raggedright
$T$/Dep.: trees and maximum depth; $d_h$: graph hidden width; $K$ ($H$): layers (heads); Ep: epochs; WD: weight decay. CE: cross-entropy; All neural regressors use standardized targets. std-MSE: MSE on these targets; d-MSE: domain-specific MSE. KL uses a categorical distribution for C and a unit-variance Gaussian for R. CL: tribe contrastive loss.
\end{table}

\paragraph{Baseline inputs.}
\emph{Fin} includes financial indicators and their missingness flags. The nine classification indicators give 18 columns; concatenating the 2023--2024 financial blocks gives 42 for regression. \emph{Fin+TV} adds frozen embeddings of RavenPack~\cite{ravenpack} news and archived images, using Qwen2-VL for regression. Each modality contributes 32 principal components fitted on covered training firms and a presence flag, giving 84 and 108 columns, respectively. We evaluate tabular models with both inputs, using four workers for RF and XGBoost.

\paragraph{Graph inputs.}
Graph baselines use financial, textual and visual features with graph structure unless stated otherwise. For regression, GATv2 and R-GCN use only financial inputs and relations (FG). TH-GNN builds local investment graphs and a global graph connecting firms that share RavenPack story identifiers.

\paragraph{CAMERA.}
We use 4-bit Llama 3.2 11B Vision Instruct~\cite{meta2024llama32vision}, a single graph propagation step ($K=1$), and one write-back after layer~20 ($\Lambda=\{20\}$). The original backbone checkpoint was released on September~25, 2024, with a pretraining data cutoff of December~2023, ruling out direct leakage of FY2025 test outcomes through backbone pretraining. We evaluate the epoch-3 checkpoint. The QLoRA rank $r_{\mathrm{L}}$ in Table~\ref{tab:baseline_hyperparameters} is distinct from the graph bottleneck width $r$ and channel residual rank $s$. We average the predictive metrics of each model and ablation over seeds 17, 23, and 42 on fixed task splits.

\paragraph{Training and checkpoint selection.}
The neural models use AdamW. Graph baselines train for 15 epochs with full-graph updates, gradient-norm clipping at 1, and chunked processing for Graph4MM. For classification, the main table reports epoch-15 graph baselines with unweighted cross-entropy. For regression, graph baselines train on standardized targets and select the checkpoint with the lowest validation RMSE on the original Z-score scale. Tabular classifiers marked \emph{bal.} assign class $c$ weight $n/(2n_c)$, where $n$ is the training size and $n_c$ is the class count.

\end{document}